\documentclass{article}

\usepackage{subcaption}
\usepackage[T1]{fontenc}
\usepackage{hyperref}
\usepackage{url}            
\usepackage{booktabs}       
\usepackage{amsfonts}       
\usepackage{nicefrac}       
\usepackage{microtype}      
\usepackage{xcolor}         
\usepackage{amsmath, amssymb}        
\usepackage{multirow}
\usepackage{graphicx}
\usepackage{enumitem}
\usepackage{colortbl}
\usepackage{lipsum} 
\usepackage{caption}
\usepackage{appendix}
\usepackage{amsthm}
\usepackage{makecell}
\usepackage{float}
\usepackage{threeparttable}
\usepackage{pifont}
\usepackage{markdown}
\usepackage{fvextra}
\usepackage[most]{tcolorbox}
\usepackage{forest}
\usepackage{listings}
\usepackage{tabularx}
\usepackage{array}
\usepackage{titletoc}
\usepackage{tikz}
\usepackage{mathtools}
\usepackage{stfloats}
\usepackage{fontawesome5}
\usepackage{twemojis}

\usetikzlibrary{positioning,arrows.meta,shapes.geometric}

\newcommand{\best}[1]{\cellcolor{gray!15}#1}
\definecolor{linkblue}{rgb}{0,0.08,0.45}

\usepackage[preprint]{icml2027}

\usepackage[capitalize,noabbrev]{cleveref}

\theoremstyle{plain}

\theoremstyle{definition}

\theoremstyle{remark}

\usepackage[textsize=tiny]{todonotes}

\icmltitlerunning{CASE: Competence-aware Selection with Error-targeted Generation Framework}

\begin{document}

\newtcbox{\code}{
    on line,
    box align=base,
    colback=gray!8,
    colframe=gray!15,
    boxrule=0.2pt,
    arc=2pt,
    left=1.2pt,
    right=1.2pt,
    top=0.3pt,
    bottom=0.3pt,
    fontupper=\ttfamily\scriptsize
}

\tcbset{
    casebox/.style={
        enhanced,
        breakable,
        colback=orange!3!white,
        colframe=orange!35!white,
        colbacktitle=orange!14!white,
        coltitle=black!75,
        fonttitle=\footnotesize\bfseries,
        boxrule=0.45pt,
        arc=1.8mm,
        outer arc=1.8mm,
        left=6pt,
        right=6pt,
        top=5pt,
        bottom=5pt,
    },
    notitlebox/.style={
        enhanced,
        breakable,
        colback=white,
        colframe=orange!60!red,
        boxrule=0.65pt,
        arc=1.8mm,
        outer arc=1.8mm,
        left=6pt,
        right=6pt,
        top=6pt,
        bottom=6pt,
    }
}

\lstdefinestyle{artifact}{
    basicstyle=\ttfamily\scriptsize,
    breaklines=true,
    breakatwhitespace=false,
    columns=fullflexible,
    keepspaces=true,
    showstringspaces=false,
    frame=single,
    rulecolor=\color{gray!35},
    backgroundcolor=\color{gray!5},
    framerule=0.4pt,
    framesep=5pt,
    xleftmargin=6pt,
    xrightmargin=6pt,
    aboveskip=5pt,
    belowskip=5pt
}

\lstdefinestyle{pythonblock}{
    style=artifact,
    language=Python,
    keywordstyle=\color{blue!65!black},
    stringstyle=\color{green!40!black},
    commentstyle=\color{gray!65}\itshape
}

\lstdefinelanguage{json}{
    basicstyle=\ttfamily\scriptsize,
    showstringspaces=false,
    breaklines=true,
    morestring=[b]",
    stringstyle=\color{green!45!black},
    literate=
     *{0}{{{\color{blue!60!black}0}}}{1}
      {1}{{{\color{blue!60!black}1}}}{1}
      {2}{{{\color{blue!60!black}2}}}{1}
      {3}{{{\color{blue!60!black}3}}}{1}
      {4}{{{\color{blue!60!black}4}}}{1}
      {5}{{{\color{blue!60!black}5}}}{1}
      {6}{{{\color{blue!60!black}6}}}{1}
      {7}{{{\color{blue!60!black}7}}}{1}
      {8}{{{\color{blue!60!black}8}}}{1}
      {9}{{{\color{blue!60!black}9}}}{1}
}

\lstdefinestyle{jsonblock}{
    style=artifact,
    language=json
}

\lstdefinestyle{mdblock}{
    style=artifact,
    basicstyle=\ttfamily\scriptsize,
    keywordstyle=\bfseries,
}

\lstdefinestyle{shellblock}{
    style=artifact,
    language=bash,
    keywordstyle=\color{blue!65!black},
    stringstyle=\color{green!40!black},
    commentstyle=\color{gray!65}\itshape
}

\twocolumn[
  \icmltitle{Learning at and Beyond the Competence Boundary for On-Policy Post-Training}



  \icmlsetsymbol{equal}{*}

  \begin{icmlauthorlist}
    \icmlauthor{Yilei Zhao}{1}
    \icmlauthor{Wentao Zhang}{1}
    \icmlauthor{Xuan Wang}{1}
    \icmlauthor{Lei Xiao}{2}
    \icmlauthor{Wei Yang Bryan Lim}{1}
  \end{icmlauthorlist}

\par
\vspace{6pt}

{
  \centering
  \small
  \href{https://elainezhao92.github.io/CASE/}{%
    \textcolor{linkblue}{[Webpage]}%
  }
  \quad
  \href{https://github.com/ElaineZhao92/CASE}{%
    \textcolor{linkblue}{[Code]}%
  }
  \quad
  \href{https://huggingface.co/ElaineZhao/CASE}{%
    \textcolor{linkblue}{[Models]}%
  }
  \par
}

  \icmlaffiliation{1}{College of Computing and Data Science, Nanyang Technological University, Singapore}
  \icmlaffiliation{2}{Alibaba Group, China}

  \icmlcorrespondingauthor{Wei Yang Bryan Lim}{bryan.limwy@ntu.edu.sg}

  \icmlkeywords{Machine Learning, ICML}

  \vskip 0.3in
]



\printAffiliationsAndNotice{}  

\begin{abstract}

On-policy post-training adapts learning to a model's current behavior, while adaptive curriculum learning adjusts task selection to its evolving competence. Yet adapting responses and selecting from existing tasks still leaves a critical gap: persistent failures reveal capability deficits but do not by themselves create the new practice needed to overcome them. To address this gap, we propose \textbf{\textsc{CASE}}, a \textbf{C}ompetence-\textbf{A}ware \textbf{S}election with \textbf{E}rror-targeted generation framework for adaptive on-policy post-training. \textbf{\textsc{CASE}} adapts both the response and task distributions: at each round, it retains tasks near the student's current competence boundary and uses a teacher agent to diagnose recurring failures and generate verified intermediate problems targeting the underlying weaknesses. The student then learns from freshly sampled responses on the selected and generated tasks using group relative policy optimization with executable rewards. We evaluate \textbf{\textsc{CASE}} with Qwen-3.5-9B across code, math, and finance, including analyses of task selection, error-targeted generation, and teacher choice. The results show complementary gains from selection and generation, with an average pass@1 improvement of 7.69 percentage points over the base model on out-of-domain benchmarks.

\end{abstract}

\section{Introduction}
\label{sec:introduction}

Large language models acquire capabilities through successive training stages~\citep{ouyang2022training}, shaped by two central choices: how they learn and what tasks they learn from. Pretraining primarily relies on large-scale static corpora~\citep{brown2020language}, while conventional post-training typically uses demonstrations, preferences, or tasks collected in advance~\citep{ouyang2022training,rafailov2023direct}. This offline setup has motivated more adaptive forms of post-training. Two directions are particularly relevant. On-policy distillation (OPD) adapts supervision to the model's current behavior~\citep{agarwal2024policy} by providing teacher feedback on student-generated trajectories, whereas curriculum learning~\citep{bengio2009curriculum} adapts the training tasks to the student's evolving competence~\citep{graves2017automated}.

\begin{figure*}[!t]
    \centering
    \includegraphics[width=0.9\linewidth]{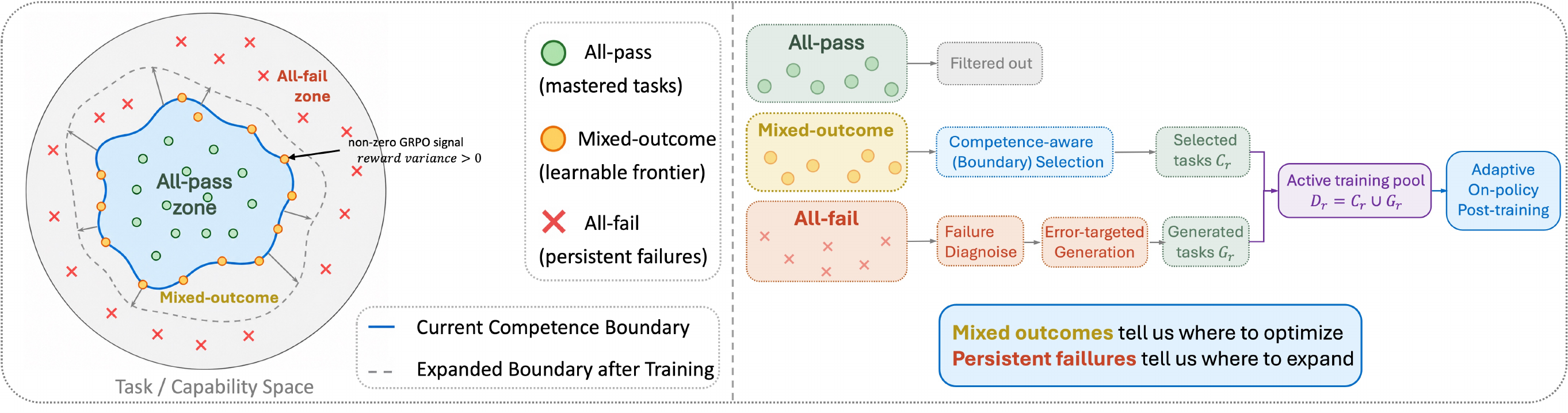}
    \caption{Empirical Competence Boundary from On-policy Rollouts.}
    \label{fig:motivation}
\vspace{-0.2cm}
\end{figure*}

These two forms of adaptation operate at different levels, yet each leaves a complementary mismatch unresolved. \textit{\textbf{From the learning perspective}}, OPD reduces the train-inference mismatch~\citep{song2026survey}, but typically keeps the task distribution fixed. As the student improves, mastered tasks become less informative and overly difficult ones remain poorly matched to its competence~\citep{kumar2010self}. \textit{\textbf{From the data perspective}}, adaptive curriculum learning addresses this task-competence mismatch~\citep{graves2017automated,zhang2025learning}, but remains limited to the existing task pool and cannot convert persistent failures into targeted new practice. Under GRPO with binary execution rewards~\citep{guo2025deepseek}, mixed-outcome groups yield non-zero within-group advantages, whereas all-pass and all-fail groups provide no reward contrast. As illustrated in Figure~\ref{fig:motivation}, mixed-outcome tasks may approximate the student's current competence boundary, while persistent failures point to capability gaps beyond it.

However, effectively integrating these mechanisms requires distinguishing tasks that are immediately learnable from persistent failures that demand targeted practice. \emph{Selection} determines which existing tasks remain informative for direct optimization, and \emph{generation} provides new practice to address unresolved weaknesses. Recent failure-driven methods, such as SENTINEL~\citep{wang2026sentinel}, generate targeted tasks from student errors but do not explicitly reassess existing tasks against the student's evolving competence. Such reassessment is important because a task that is initially unsolved may later become suitable for direct optimization and eventually become mastered. This motivates a closed-loop curriculum that integrates competence-aware selection with error-targeted generation, continually adapting the training pool as the student evolves.

Building on this view, we introduce \textbf{\textsc{CASE}}, a \textbf{C}ompetence-\textbf{A}ware \textbf{S}election with \textbf{E}rror-targeted generation framework. We characterize the student's current competence boundary through mixed-outcome tasks, where the student succeeds on some rollouts but fails on others, and retain these tasks for direct optimization. Persistent failures instead reveal unresolved capability gaps and guide a teacher agent to generate new verified problems. Rather than providing target responses or token-level supervision, the teacher serves as a black-box curriculum generator, and the student learns from fresh on-policy responses using execution-based GRPO. In this way, \textbf{\textsc{CASE}} adapts the training curriculum while keeping learning grounded in the student's own on-policy experience.

We evaluate \textbf{\textsc{CASE}} using \texttt{Qwen-3.5-9B} as the base model across code, math, and finance benchmarks. Our experiments address three research questions. \textbf{(i)} Does competence-aware construction improve on-policy post-training? \textbf{(ii)} What does error-targeted generation contribute beyond boundary selection alone? \textbf{(iii)} How does teacher choice affect the effectiveness of our method? These questions examine the effects of competence-aware task selection, targeted curriculum expansion, and teacher choice on adaptive on-policy post-training. Our contributions are threefold:

\begin{itemize}[leftmargin=0.5cm,itemsep=1pt,topsep=2pt]

    \item We identify two complementary dimensions of adaptive on-policy post-training, adapting responses to the current policy and adapting tasks to the student's evolving competence.

    \item We propose \textbf{\textsc{CASE}}, which combines competence-aware selection with error-targeted generation. It retains mixed-outcome tasks near the competence boundary and turns persistent failures into new verified practice.

    \item We conduct an extensive evaluation of \textbf{\textsc{CASE}} with 3 teacher models across 3 code validation benchmarks and 9 out-of-domain benchmarks. Our experiment systematically examines the effects of task selection, failure-targeted task generation, and teacher choice. The results show that \textbf{\textsc{CASE}} provides complementary gains, achieving an average +7.69 pass@1 improvement over the base model on out-of-domain benchmarks.

\end{itemize}
\section{Related Work}

\subsection{On-policy distillation}

Conventional distillation~\citep{hinton2015distilling} for autoregressive language models is predominantly off-policy, training students on fixed or teacher-generated sequences and thus introducing train--inference mismatch~\citep{song2026survey}. On-policy distillation (OPD) instead learns from student-generated trajectories, allowing the training signal to better reflect the student's current behavior~\citep{agarwal2024policy}. 
Existing OPD methods differ mainly in how the teacher signal is obtained.
\textit{White-box OPD} uses teacher logits or probabilities, with GKD~\citep{agarwal2024policy} matching token-level distributions, MiniLLM~\citep{gu2024minillm} optimizing sequence-level reverse KL, and DistiLLM~\citep{ko2024distillm} improving stability with skewed KL objectives.
\textit{Black-box OPD} relies on teacher-generated text or scalar feedback when full teacher distributions are inaccessible~\citep{jiang2023lion,ye2025black}. 
\textit{Self-distillation} further removes the external teacher and derives signals from the model itself~\citep{shenfeld2026self,hubotter2026reinforcement}.
Across these settings, OPD adapts learning over student-generated responses, whereas our method adapts the tasks the student encounters.

\subsection{Curriculum Learning}
Curriculum learning organizes training tasks by difficulty, traditionally progressing from easier to harder instances~\citep{bengio2009curriculum}. Recent work has shifted from predefined curricula~\citep{weinshall2018curriculum} toward adaptive task selection and generation based on the learner's evolving competence~\citep{wang2021survey,zhang2025learning}.

In reinforcement learning, unsupervised environment design (UED) makes the training-task distribution responsive to the agent's capabilities by generating suitable environments~\citep{dennis2020emergent}. Its combination with prioritized replay allows newly generated challenges and informative previously encountered environments to shape the curriculum together~\citep{jiang2021replay}. The agent's performance therefore informs both the construction of new tasks and the reuse of existing ones. For language models, reasoning problems play a similar curricular role to environment instances. Outcome variability can guide which problems are selected for training~\citep{foster2026lilo}, while learning progress and diagnosed failures can guide the construction of new practice~\citep{sundaram2026teaching,wang2026sentinel}. CASE uses mixed-outcome rollouts to select problems from the accumulated pool and recurring validation errors to guide verified problem generation. The expanded pool is then reassessed as the student evolves.




\section{Preliminary}
\label{sec:preliminary}


\subsection{On-Policy Post-Training with GRPO}
\label{sec:prelim_grpo}

Let $\mathcal{D}$ denote the current training-task distribution and
$\pi_\theta$ the student policy. For each task $x\sim\mathcal{D}$,
the behavior policy $\pi_{\theta_{\mathrm{old}}}$ samples a group of $G$ responses,
\begin{equation}
    y_i \sim \pi_{\theta_{\mathrm{old}}}(\cdot \mid x),
    \qquad i=1,\ldots,G.
\end{equation}
Each response is evaluated by a verifiable reward function $r_i = \mathcal{R}(x,y_i)$. We focus on tasks with binary outcome rewards
$r_i\in\{0,1\}$, where $r_i=1$ indicates a correct response and
$r_i=0$ otherwise. Such rewards can be obtained automatically from deterministic verification procedures, including exact-answer matching and execution-based evaluation.

Group relative policy optimization (GRPO)~\citep{guo2025deepseek} estimates each response's advantage relative to the rewards of other responses sampled for the same task, avoiding a separate value model. Given group rewards $\{r_i\}_{i=1}^{G}$, the advantage is
\begin{equation}
\label{eq:grpo-advantage}
    A_i =
    \frac{
        r_i - \frac{1}{G}\sum_{j=1}^{G} r_j
    }{
        \operatorname{Std}_{j\in[G]}[r_j] + \epsilon
    },
\end{equation}
where $\epsilon$ is a small constant for numerical stability.
GRPO adopts the clipped surrogate objective of proximal policy
optimization (PPO)~\citep{schulman2017proximal}. For token $y_{i,t}$
in response $y_i$, define the policy ratio as
\begin{equation}
\label{eq:grpo-ratio}
\rho_{i,t}(\theta)=
\frac{\pi_{\theta}(y_{i,t}\mid x,y_{i,<t})}
{\pi_{\theta_{\mathrm{old}}}(y_{i,t}\mid x,y_{i,<t})}.
\end{equation}
Using $\mathbb{E}_{i,t}$ to denote averaging over sampled responses
and their tokens, the GRPO objective is
\begin{equation}
\label{eq:grpo-objective}
\mathcal{J}_{\mathrm{GRPO}}(\theta)
=
\mathbb{E}_{i,t}\!\left[
\min\!\left(
\rho_{i,t}A_i,\,
\operatorname{clip}(\rho_{i,t},1-\varepsilon_c,1+\varepsilon_c)A_i
\right)\right],
\end{equation}
where $\varepsilon_c$ denotes the clipping range.
As training proceeds, $\pi_{\theta_{\mathrm{old}}}$ is refreshed from
the evolving student policy, so newly collected rollouts continually
reflect the student's current behavior.

\subsection{Task-Level Outcome Signals}
\label{sec:prelim_task_signal}

The group structure of GRPO also provides a natural signal for
characterizing the student's competence on each task. We summarize the
outcomes of task $x$ by its empirical success rate
\begin{equation}
\label{eq:task-success-rate}
    \bar{r}(x)
    =
    \frac{1}{G}\sum_{i=1}^{G} r_i.
\end{equation}
Under binary rewards, the rollout group falls into three regimes:
\begin{equation}
\label{eq:task-outcome-regimes}
\bar{r}(x)=1,
\quad
0<\bar{r}(x)<1,
\quad
\bar{r}(x)=0,
\end{equation}
corresponding to all-pass, mixed-outcome, and all-fail groups, respectively.
For all-pass and all-fail groups, identical rewards yield $A_i=0$ in Equation~\ref{eq:grpo-advantage}, whereas mixed-outcome groups provide non-zero group-relative signals. These regimes evolve with the student policy: a task may move from all-fail to mixed-outcome and eventually to all-pass as training progresses. Hence, task informativeness must be reassessed throughout training, motivating the adaptive curriculum in Section~\ref{sec:adaptive-curriculum}.
\section{Method}
\label{sec:method}

\begin{figure*}[!t]
    \centering
    \includegraphics[width=\textwidth]{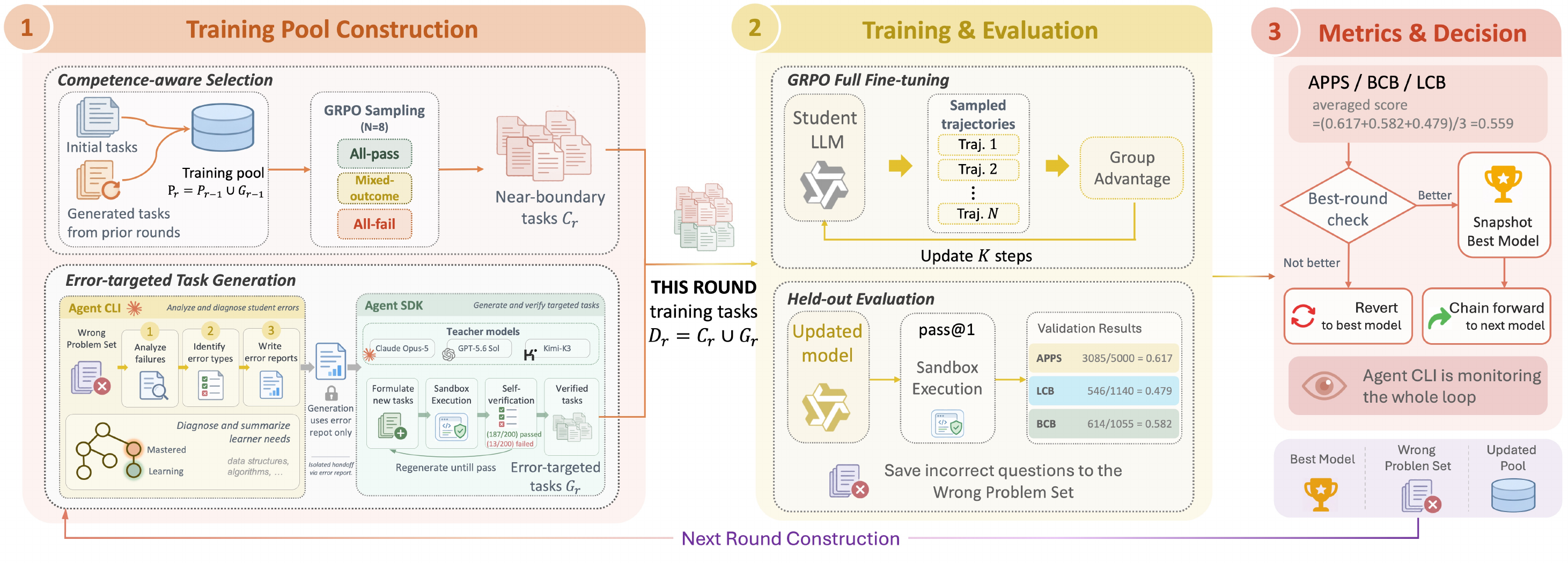}
    \caption{\textbf{One round of \textsc{CASE}.}
    The round-initialized student first filter accumulated task pool according to its rollout outcomes, and the resulting set is combined with Agent SDK's targeted tasks for post-training on fresh on-policy trajectories. Subsequent evaluation provides the wrong problem set for the next round of error analysis, and the averaged score on validation sets determines the model initialization for the next round.
    }
    \label{fig:opd-round}
\end{figure*}

We improve the reasoning capability of a student LLM through successive rounds of adaptive on-policy post-training, as illustrated in Figure~\ref{fig:opd-round}. Each round adapts the task distribution in two complementary ways. Rollout outcomes on the accumulated task pool identify tasks that remain informative for optimization, while failures on held-out validation sets reveal recurring capability gaps for targeted task generation. The selected and generated tasks are combined into an active training pool, on which the student is optimized with fresh on-policy trajectories using GRPO. After training, evaluation provides the failure feedback and model-selection signal for the next round.

\subsection{Adaptive Curriculum}
\label{sec:adaptive-curriculum}

Let $\mathcal{P}_r$ denote the full task pool accumulated before round $r$. We evaluate $\mathcal{P}_r$ with the current student and retain tasks $\mathcal{C}_r\subseteq\mathcal{P}_r$ that are matched to its current competence. Agent SDK generates and verifies a task set $\mathcal{G}_r$ from the error reports produced by Agent CLI. Together, the two subsets form the active training pool for round $r$: $\mathcal{D}_r=\mathcal{C}_r\cup\mathcal{G}_r$.

\paragraph{Competence-aware Selection.}
The first round serves as a warm-up over the initial task pool, with $\mathcal{C}_0=\mathcal{P}_0$ and $\mathcal{G}_0=\varnothing$. For each subsequent round, the round-initialized student samples $K$ responses $y_i\sim\pi_{\theta_r}(\cdot\mid x)$ for every task $x\in\mathcal{P}_r$. Each response is evaluated by the binary verifier $\mathcal{R}$ through the task's associated test suite. Following the task-level outcome regimes characterized in Section~\ref{sec:prelim_task_signal}, we compute the round-specific empirical success rate
$\widehat p_r(x)$ and retain tasks:
\begin{equation}
    \widehat p_r(x)
    =
    \frac{1}{K}\sum_{i=1}^{K}\mathcal{R}(x,y_i),
    \mathcal{C}_r
    =
    \left\{
        x\in\mathcal{P}_r:
        0<\widehat p_r(x) <1
    \right\}.
    \label{eq:curriculum-filter}
\end{equation}
Thus, $\mathcal{C}_r$ retains tasks on which the current student exhibits mixed outcomes, providing empirical evidence that they lie near its current competence boundary and avoiding the degenerate group-relative signals associated with all-pass or all-fail groups. Re-estimating $\widehat p_r(x)$ in each round allows the curriculum to track the student's evolving competence,yielding a curriculum that adapts to the evolving policy rather than following a fixed easy-to-hard ordering.

\paragraph{Error-targeted task generation.}
Consistently failed tasks provide little group-relative signal yet reveal systematic capability gaps, which we use to guide targeted task generation. For each round $r>0$, Agent CLI (command-line interface), which serves as the failure-diagnosis agent, analyzes the wrong problem set $\mathcal{W}_{r-1}$ collected from the preceding evaluation and groups the student's failures by algorithmic structure and likely failure mode. It produces dataset-specific error reports that summarize recurring conceptual gaps, reasoning errors, implementation pitfalls, and missed edge cases. 

We explicitly separate this diagnostic stage from task generation. Agent SDK (software development kit), which serves as the task-generation agent, receives only these reports, together with dataset-specific format examples and the requested task counts, but has no access to the original problems in $\mathcal{W}_{r-1}$, preventing direct reformulation of failed instances. The reports specify which capability gaps to target, while the examples constrain generated tasks to the schema and evaluation format of the corresponding dataset.

Each generated task $x$ is accompanied by a reference solution $s_x$ and a
test specification $z_x$. Depending on the dataset, evaluation may be based on
input-output cases, function calls, or unit tests. Let $\tau_x$ denote the
corresponding evaluation interface. Each generated task is verified in a
sandbox using the same execution-based grader employed during training, and
only tasks satisfying
\begin{equation}
    \operatorname{Verify}(s_x,\tau_x,z_x)=1
\end{equation}
are retained; invalid and duplicate tasks are discarded. The accepted tasks
constitute $\mathcal{G}_r$, and are added to the cumulative task pool for subsequent rounds through $\mathcal{P}_{r+1} = \mathcal{P}_r\cup\mathcal{G}_r$.

\subsection{Curriculum-Guided On-Policy Training}
\label{sec:on-policy-optimization}

Given the adaptive training pool $\mathcal{D}_r$, we optimize all student parameters using standard GRPO. Our method does not modify the learning objective; instead, it adapts the task distribution on which on-policy optimization is performed. For each task $x\in\mathcal{D}_r$, the current student samples a group of $G$ responses, which are evaluated by the binary execution reward and optimized using the group-normalized advantages. After curriculum construction, GRPO is performed using fresh on-policy responses from the current student, independent of those used for task selection.

Rather than using teacher solutions for supervised fine-tuning~\citep{ouyang2022training} or imitation learning~\citep{gudibande2023false}, we train the student entirely from its own responses and execution-based rewards. For each generated task, the reference solution is used only to verify correctness and executability, and is never used as a training target. For each generated task, the reference solution is used only to verify correctness and executability, and is not used as a training target. The student instead generates its own group of responses and learns from their verifiable outcomes through group-relative advantages. Thus, the teacher determines \emph{what the student should practice}, and GRPO learns from the student's own on-policy experience.

\subsection{Closed-Loop Adaptation}
\label{sec:closed-loop-adaptation}

Inspired by auto-research~\citep{karpathy2026autoresearch}, we organize post-training as a closed loop across rounds, where evaluation feedback guides model progression and prevents substantial regressions from carrying forward. At round $r$, the round-initialized student $\theta_r^{\mathrm{in}}$ first evaluates the cumulative task pool to obtain the competence-aware subset $\mathcal C_r$, which is combined with the generated tasks to form the training pool $\mathcal D_r$. The student is optimized on $\mathcal D_r$, producing the updated model $\theta_r$. We then evaluate $\theta_r$ on the held-out validation sets and obtain two forms of feedback: the wrong problem set $\mathcal{W}_r$, which reveals capability gaps for the next round, and an average validation score $s_r$, which indicates whether training has improved overall performance.

We therefore maintain the best-performing student observed so far. If the current student achieves a new best validation score, it replaces the historical best. Otherwise, it
is still used to initialize the next round unless its score falls more than a
tolerance $\delta$ below the historical best, in which case the current update
is discarded and training reverts to the best-performing model. Formally, let
$s_r^{\mathrm{best}}=\max_{0\leq j\leq r}s_j$ and
$\theta_r^{\mathrm{best}}$ denote the corresponding model. The next round is
initialized as
\begin{equation}
    \theta_{r+1}^{\mathrm{in}}
    =
    \begin{cases}
        \theta_r,
        & s_r \geq s_r^{\mathrm{best}}-\delta,\\
        \theta_r^{\mathrm{best}},
        & s_r < s_r^{\mathrm{best}}-\delta.
    \end{cases}
    \label{eq:model-selection}
\end{equation}

Meanwhile, Agent CLI analyzes $\mathcal{W}_r$ to guide the construction of
$\mathcal{G}_{r+1}$, which expands the cumulative pool
$\mathcal{P}_{r+1}$. The selected student then reassesses this updated pool to
construct $\mathcal{C}_{r+1}$ and the next training pool
$\mathcal{D}_{r+1}$. In this way, evaluation closes the loop by jointly
controlling model progression and curriculum adaptation across rounds.

\section{Experiments}
\label{sec:experiment}

\subsection{Experimental Design}
\label{sec:exp-setup}

Our evaluation covers code, math and finance benchmarks, which assess structured reasoning under different task formats and correctness signals. Together, they test whether training on executable code problems improves the student's reasoning performance across domains.

\paragraph{Training, validation, and test datasets.}
We use APPS-train~\citep{hendrycks2021measuring} as the initial training pool because its executable tests support automatic reward computation and competence-aware task selection. Code reasoning is evaluated on APPS-test, LiveCodeBench (LCB)~\citep{jain2025livecodebench}, and BigCodeBench (BCB)~\citep{zhuo2025bigcodebench} to cover complementary sources of difficulty and execution environments. APPS supports both standard-input and call-based tests, LCB contributes recent contest problems, and BCB adds function-level tasks with dependencies drawn from 139 libraries. These benchmarks assess generalization beyond the training distribution, with their mean pass@1 after each round determining checkpoint carryover. Errors from the same evaluation guide task generation for the next round. To assess generality across domains, we also evaluate benchmarks in math and finance scenario, which do not participate in the whole loop. Details of the training, validation, and test datasets are provided in Table~\ref{tab:setup}.

\begin{table}[!t]
    \centering
    \caption{Overview of the datasets used for training, validation, and cross-domain testing.}
    \small
    \setlength{\tabcolsep}{3pt}
    \resizebox{\columnwidth}{!}{%
    \begin{tabular}{l|llll}
    \toprule
    \textbf{Benchmark} & \textbf{Domain} & \textbf{Split} & \textbf{\# Tasks} & \makecell{\textbf{\# Problem}\\\textbf{Tokens}\textsuperscript{*}}\\
    \midrule
    APPS-train~\citep{hendrycks2021measuring} & code & train & 4449 & 395.6/13606 \\
    APPS-test~\citep{hendrycks2021measuring} & code & val & 5000 & 501.0/1852 \\
    LiveCodeBench~\citep{jain2025livecodebench} & code & val & 1055 & 152.9/1291 \\
    BigCodeBench~\citep{zhuo2025bigcodebench} & code & val & 1140 & 599.1/2953 \\

    CodeContests~\citep{li2022competition} & code & test & 276 & 638.6/1459 \\
    GSM8K~\citep{cobbe2021training} & math & test & 1319 & 61.2/188 \\
    MATH500~\citep{lightman2024let} & math & test & 500 & 72.3/831 \\
    AIME25~\citep{balunovic2026matharena} & math & test & 30 & 192.9/796 \\
    AIME24~\citep{huggingfaceh4_aime2024} & math & test & 30 & 107.3/393 \\
    HMMT26~\citep{dekoninck2026beyond} & math & test & 33 & 94.4/217 \\
    HMMT25~\citep{dekoninck2026beyond} & math & test & 30 & 108.7/647 \\
    FinanceReasoning~\citep{tang2025financereasoning} & finance & test & 2238 & 473.5/2480 \\
    FinChain~\citep{xie2026finchain} & finance & test & 2,900 & 71.2/256 \\
    
    \bottomrule
    \end{tabular}
    }
    
    \begin{tablenotes}
        \scriptsize
        \item[] \textsuperscript{*} \textit{\# Problem Tokens} values are reported in Avg./Max. format.
    \end{tablenotes}

    \label{tab:setup}
\end{table}

\begin{figure*}[!t]
    \centering
    \includegraphics[width=\textwidth]{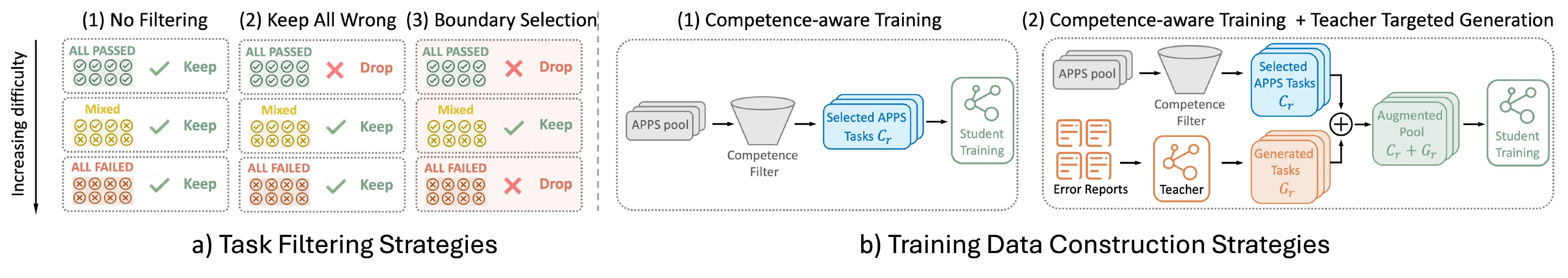}
    \caption{(a) Task filtering under \textit{No Filtering}, \textit{Keep All Wrong}, and \textit{Boundary Selection}. (b) Competence-aware training versus teacher-targeted generation.}
    \label{fig:filtering-strategies}
\end{figure*}
\begin{figure*}[!h]
    \centering

    \begin{minipage}[t]{0.53\textwidth}
        \vspace{0pt}
        \centering
        \captionof{table}{Round-wise training-pool sizes.}
        \label{tab:round-wise_training_pool}
        \small
        \renewcommand{\arraystretch}{1.1}
        \setlength{\tabcolsep}{5pt}

        \begin{threeparttable}
        \resizebox{\linewidth}{!}{
            \begin{tabular}{lccc}
                \toprule
                R & No Filtering & Keep All Wrong & Boundary Selection \\
                \midrule
                0  & 4449 (initial) & 4449 (initial) & 4449 (initial) \\
                1  & 4649 \scriptsize( + teacher 200) & 3162 \scriptsize( - all pass 1487) & 1559 \scriptsize ( - all fail 1603) \\
                2  & 4849 \scriptsize( + teacher 200) & 3110 \scriptsize( - all pass 1739) & 1529 \scriptsize ( - all fail 1581) \\
                3  & 5049 \scriptsize( + teacher 200) & 3030 \scriptsize( - all pass 2019) & 1452 \scriptsize ( - all fail 1578) \\
                4  & 5249 \scriptsize( + teacher 200) & 2983 \scriptsize( - all pass 2266) & 1366 \scriptsize ( - all fail 1617) \\
                5  & 5449 \scriptsize( + teacher 200) & 3069 \scriptsize( - all pass 2380) & 1357 \scriptsize ( - all fail 1712) \\
                \bottomrule
            \end{tabular}
        }
        \end{threeparttable}
    \end{minipage}
    \hfill
    \begin{minipage}[t]{0.42\textwidth}
        \vspace{0cm}
        \centering
        \captionsetup{skip=2pt}
        \includegraphics[width=\linewidth]{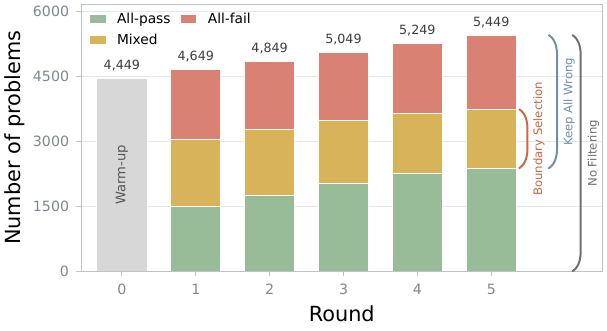}
        \captionof{figure}{Training-pool composition}
        \label{fig:training_pool_composition}
    \end{minipage}
\end{figure*}

\begin{figure*}[!h]
    \vspace{-0.4cm}
    \centering
    \includegraphics[width=\textwidth]{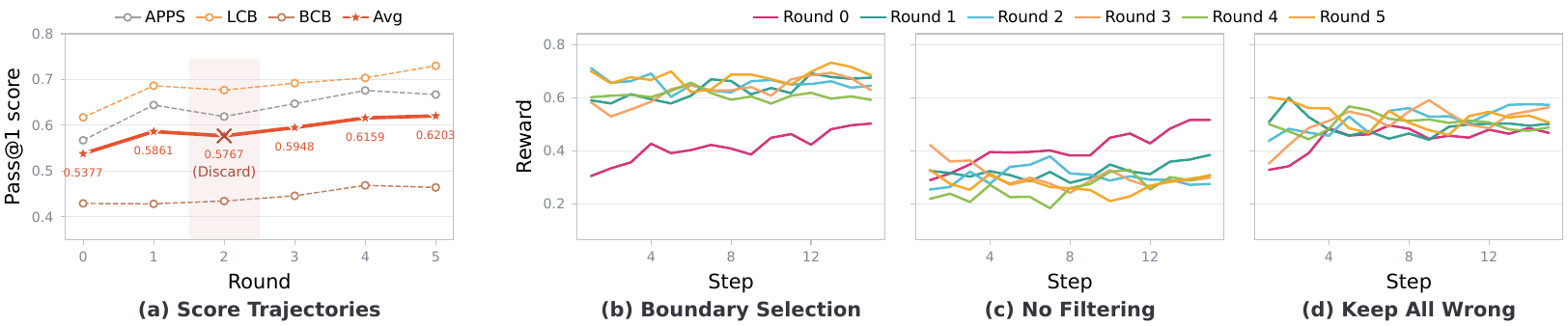}
    \caption{Score and reward trajectories under different filtering strategies. (a) Boundary selection strategy validation. (b-d) Training rewards under three filtering strategies.}
    \label{fig:scores_and_rewards}
\end{figure*}

\paragraph{Baselines.}

We group baselines into inference-only models, RL post-training methods, and closed-loop training frameworks. The \textit{inference-only} methods includes locally deployed open-source LLMs with substantially larger parameter counts than the student, including GPT-OSS-20B/120B~\citep{openai2025gptoss}, the Gemma 4 families~\citep{gemmateam2026gemma4} and the Llama families~\citep{meta2025llama4,grattafiori2024llama}. We further include the frontier teacher models Claude Opus-5~\citep{anthropic2026opus5}, GPT-5.6-sol~\citep{openai2026gptsol}, and Kimi-K3~\citep{team2026kimi}, all accessed via APIs. The comparison results are reported in Table~\ref{tab:exp_rq1}.

The \textit{RL post-training} group compares methods that primarily modify the optimization or sampling procedure while retaining the existing task pool. Starting from the same \texttt{Qwen-3.5-9B} base model, we apply GRPO~\citep{shao2024deepseekmath} to the original training data and include DAPO~\citep{yu2026dapo}, whose dynamic sampling oversamples prompts and keeps rollout groups with reward variation to maintain effective learning signals. We compare these methods with our competence-aware selection variants under the same student model and training setting in Table~\ref{tab:grpo_dapo}.

\textit{Closed-loop training frameworks} use feedback from the learner to construct or select subsequent training tasks or environments. SOAR~\citep{sundaram2026teaching} evaluates generated curricula according to the resulting student improvement. SPADE~\citep{liu2026spade} uses designer--solver self-play to construct executable environments near the solver's capability boundary. SENTINEL~\citep{wang2026sentinel} analyzes failed trajectories and generates targeted tasks that address recurring errors. Because these methods were originally developed for different task settings, we adapt them to code reasoning as detailed in Appendix~\ref{appendix:rq4}.

\begin{table*}[!t]
\centering
\caption{Pass@1 comparison of inference-only baselines, teacher models, and CASE variants. Mean over 5 independent runs; mean $\pm$ standard deviation is reported in Table~\ref{tab:repeated_runs}.}
\renewcommand{\arraystretch}{1.1}   
\setlength{\tabcolsep}{5pt}         
\begin{threeparttable}
\resizebox{1.0\textwidth}{!}{ 
\begin{tabular}{c|l|lll|lllllllll}
\hline
\addlinespace[2pt]
    \textbf{Setup} & \textbf{Models} & \textbf{APPS} & \textbf{LCB(v6)} & \textbf{BCB} & \textbf{CodeCont.} & \textbf{GSM8K} & \textbf{MATH500} & \textbf{AIME25} & \textbf{AIME24} & \textbf{HMMT26} & \textbf{HMMT25} & \textbf{FinReason} & \textbf{FinChain} \\

\hline
\addlinespace[1pt]
    \multirow{10}{*}{\rotatebox[origin=c]{90}{\textit{Inference only}}}
    & GPT-oss-20B  & 70.21 & 70.46 & 42.04 & 50.94 & 95.42 & 95.88 & 72.67 & 70.00 & 41.21 & 38.00 & 74.24 & 79.29 \\
    & GPT-oss-120B & 79.34 & 76.13 & 38.68 & 60.51 & 96.12 & 97.00 & 80.67 & 77.33 & 57.58 & 56.00 & 82.65 & 83.54 \\
    & Llama-4-Scout-17B-16E & 51.28 & 33.74 & 37.28 & 36.23 & 83.05 & 75.00 & 26.67 & 26.67 & 12.12 & 6.67 & 56.77 & 57.26 \\
    & Llama-3.3-70B-Instruct & 36.18 & 33.84 & 33.84 & 28.43 & 84.26 & 77.08 & 4.67 & 26.00 & 4.24 & 2.00 & 59.62 & 60.28 \\
    & Llama-3.1-8B-Instruct  & 9.75 & 16.04 & 23.19 & 6.96 & 84.17 & 48.24 & 0.00 & 3.33 & 1.82 & 0.67 & 38.66 & 35.52 \\
    & Gemma-4-12B-it     & 49.12 & 68.24 & 37.47 & 35.07 & 95.01 & 93.52 & 62.00 & 72.67 & 43.03 & 50.00 & 76.37 & 65.48 \\
    & Gemma-4-31B-it     & 87.14 & 83.41 & 41.23 & 74.28 & 95.88 & 99.32 & 90.67 & 92.00 & 79.39 & 81.33 & 83.83 & 84.23 \\
    \rowcolor{gray!15}
    \cellcolor{white} & Qwen-3.5-9B (base) & 47.35 & 54.31 & 43.00 & 30.94 & 68.73 & 86.12 & 56.67 & 63.33 & 32.73 & 46.67 & 84.23 & 80.58 \\
    & Claude Opus-5    & 82.70 & 74.20 & 55.88 & 67.03 & 97.57 & 99.20 & 100.00 & 100.00 & 63.64 & 70.00 & 86.01 & 85.76 \\
    & GPT-5.6 Sol & 89.30 & 87.68 & 54.04 & 81.88 & 95.98 & 98.80 & 100.00 & 100.00 & 84.85 & 86.67 & 92.23 & 86.14\\
    & Kimi-K3     & 79.52 & 74.50 & 54.21 & 55.80 & 97.73 & 98.60 & 93.33 & 93.33 & 63.64 & 76.67 & 90.39 & 81.31\\
\hline

\multirow{12}{*}{\rotatebox[origin=c]{90}{\textit{APPS + Teacher}}}
& \multicolumn{11}{l}{\textbf{\textsc{CASE}} (with \texttt{Claude Opus-5} as teacher)} \\

& \quad -w/- No Filtering
& 60.12 {\scriptsize\color{green!45!black} +12.77}
& 63.37 {\scriptsize\color{green!45!black} +9.06}
& 44.56 {\scriptsize\color{green!45!black} +1.56}
& 41.29 {\scriptsize\color{green!45!black} +10.35}
& 71.04 {\scriptsize\color{green!45!black} +2.31}
& 88.24 {\scriptsize\color{green!45!black} +2.12}
& 66.00 {\scriptsize\color{green!45!black} +9.33}
& 55.33 {\scriptsize\color{red!70!black} -8.00}
& 37.58 {\scriptsize\color{green!45!black} +4.85}
& 48.00 {\scriptsize\color{green!45!black} +1.33}
& 86.56 {\scriptsize\color{green!45!black} +2.33}
& 81.61 {\scriptsize\color{green!45!black} +1.03} \\

& \quad -w/- Keep All Wrong
& 66.97 {\scriptsize\color{green!45!black} +19.62}
& 71.68 {\scriptsize\color{green!45!black} +17.37}
& 46.16 {\scriptsize\color{green!45!black} +3.16}
& 40.58 {\scriptsize\color{green!45!black} +9.64}
& 69.37 {\scriptsize\color{green!45!black} +0.64}
& 88.04 {\scriptsize\color{green!45!black} +1.92}
& 60.67 {\scriptsize\color{green!45!black} +4.00}
& 67.33 {\scriptsize\color{green!45!black} +4.00}
& 40.61 {\scriptsize\color{green!45!black} +7.88}
& 46.67 {\scriptsize +0.00}
& 86.77 {\scriptsize\color{green!45!black} +2.54}
& 81.33 {\scriptsize\color{green!45!black} +0.75} \\

& \quad -w/- \textbf{Boundary Selection}
& 66.33 {\scriptsize\color{green!45!black} +18.98}
& 69.48 {\scriptsize\color{green!45!black} +15.17}
& 45.32 {\scriptsize\color{green!45!black} +2.32}
& 43.91 {\scriptsize\color{green!45!black} +12.97}
& 74.37 {\scriptsize\color{green!45!black} +5.64}
& 90.44 {\scriptsize\color{green!45!black} +4.32}
& 75.33 {\scriptsize\color{green!45!black} +18.66}
& 67.33 {\scriptsize\color{green!45!black} +4.00}
& 49.09 {\scriptsize\color{green!45!black} +16.36}
& 48.67 {\scriptsize\color{green!45!black} +2.00}
& 86.92 {\scriptsize\color{green!45!black} +2.69}
& 82.37 {\scriptsize\color{green!45!black} +1.79} \\

& \multicolumn{11}{l}{\textbf{\textsc{CASE}} (with \texttt{GPT-5.6 Sol} as teacher)} \\

& \quad -w/- No Filtering
& 67.28 {\scriptsize\color{green!45!black} +19.93}
& 69.31 {\scriptsize\color{green!45!black} +15.00}
& 45.28 {\scriptsize\color{green!45!black} +2.28}
& 41.59 {\scriptsize\color{green!45!black} +10.65}
& 72.92 {\scriptsize\color{green!45!black} +4.19}
& 94.92 {\scriptsize\color{green!45!black} +8.80}
& 60.00 {\scriptsize\color{green!45!black} +3.33}
& 68.00 {\scriptsize\color{green!45!black} +4.67}
& 44.85 {\scriptsize\color{green!45!black} +12.12}
& 52.00 {\scriptsize\color{green!45!black} +5.33}
& 86.53 {\scriptsize\color{green!45!black} +2.30}
& 82.62 {\scriptsize\color{green!45!black} +2.04} \\

& \quad -w/- Keep All Wrong
& 66.76 {\scriptsize\color{green!45!black} +19.41}
& 71.28 {\scriptsize\color{green!45!black} +16.97}
& 45.53 {\scriptsize\color{green!45!black} +2.53}
& 41.74 {\scriptsize\color{green!45!black} +10.80}
& 73.60 {\scriptsize\color{green!45!black} +4.87}
& 89.68 {\scriptsize\color{green!45!black} +3.56}
& 60.67 {\scriptsize\color{green!45!black} +4.00}
& 70.00 {\scriptsize\color{green!45!black} +6.67}
& 37.58 {\scriptsize\color{green!45!black} +4.85}
& 50.00 {\scriptsize\color{green!45!black} +3.33}
& 87.53 {\scriptsize\color{green!45!black} +3.30}
& 81.97 {\scriptsize\color{green!45!black} +1.39} \\

& \quad -w/- \textbf{Boundary Selection}
& 68.75 {\scriptsize\color{green!45!black} +21.40}
& 72.36 {\scriptsize\color{green!45!black} +18.05}
& 45.96 {\scriptsize\color{green!45!black} +2.96}
& 45.36 {\scriptsize\color{green!45!black} +14.42}
& 74.77 {\scriptsize\color{green!45!black} +6.04}
& 88.76 {\scriptsize\color{green!45!black} +2.64}
& 64.67 {\scriptsize\color{green!45!black} +8.00}
& 72.00 {\scriptsize\color{green!45!black} +8.67}
& 46.67 {\scriptsize\color{green!45!black} +13.94}
& 56.67 {\scriptsize\color{green!45!black} +10.00}
& 87.30 {\scriptsize\color{green!45!black} +3.07}
& 82.52 {\scriptsize\color{green!45!black} +1.94} \\

& \multicolumn{11}{l}{\textbf{\textsc{CASE}} (with \texttt{Kimi-K3} as teacher)} \\

& \quad -w/- No Filtering
& 64.59 {\scriptsize\color{green!45!black} +17.24}
& 69.19 {\scriptsize\color{green!45!black} +14.88}
& 45.12 {\scriptsize\color{green!45!black} +2.12}
& 43.45 {\scriptsize\color{green!45!black} +12.51}
& 76.09 {\scriptsize\color{green!45!black} +7.36}
& 91.84 {\scriptsize\color{green!45!black} +5.72}
& 62.00 {\scriptsize\color{green!45!black} +5.33}
& 72.67 {\scriptsize\color{green!45!black} +9.34}
& 43.03 {\scriptsize\color{green!45!black} +10.30}
& 52.67 {\scriptsize\color{green!45!black} +6.00}
& 86.99 {\scriptsize\color{green!45!black} +2.76}
& 81.94 {\scriptsize\color{green!45!black} +1.36} \\

& \quad -w/- Keep All Wrong
& 62.48 {\scriptsize\color{green!45!black} +15.13}
& 67.79 {\scriptsize\color{green!45!black} +13.48}
& 45.04 {\scriptsize\color{green!45!black} +2.04}
& 41.30 {\scriptsize\color{green!45!black} +10.36}
& 71.78 {\scriptsize\color{green!45!black} +3.05}
& 90.64 {\scriptsize\color{green!45!black} +4.52}
& 61.33 {\scriptsize\color{green!45!black} +4.66}
& 72.00 {\scriptsize\color{green!45!black} +8.67}
& 40.61 {\scriptsize\color{green!45!black} +7.88}
& 51.33 {\scriptsize\color{green!45!black} +4.66}
& 86.80 {\scriptsize\color{green!45!black} +2.57}
& 81.67 {\scriptsize\color{green!45!black} +1.09} \\

& \quad -w/- \textbf{Boundary Selection}
& 71.10 {\scriptsize\color{green!45!black} +23.75}
& 72.40 {\scriptsize\color{green!45!black} +18.09}
& 45.67 {\scriptsize\color{green!45!black} +2.67}
& 47.10 {\scriptsize\color{green!45!black} +16.16}
& 75.72 {\scriptsize\color{green!45!black} +6.99}
& 93.84 {\scriptsize\color{green!45!black} +7.72}
& 65.33 {\scriptsize\color{green!45!black} +8.66}
& 72.00 {\scriptsize\color{green!45!black} +8.67}
& 44.24 {\scriptsize\color{green!45!black} +11.51}
& 52.00 {\scriptsize\color{green!45!black} +5.33}
& 87.75 {\scriptsize\color{green!45!black} +3.52}
& 82.46 {\scriptsize\color{green!45!black} +1.88} \\
\addlinespace[2pt]
\hline
\end{tabular}
}

\end{threeparttable}
\label{tab:exp_rq1}
\end{table*}

\vspace{-0.2cm}

\paragraph{Implementation details.}
Across all experiments, post-training runs for six rounds, indexed from 0 to 5. We set the checkpoint-selection tolerance in Eq.~\ref{eq:model-selection} to $\delta=0.05$. Round 0 uses the complete APPS-train pool without difficulty filtering or teacher-generated tasks, and its evaluation errors provide the initial failure profile for subsequent targeted generation. From round 1 onward, the current student generates 8 rollouts per problem to estimate its problem-level competence. Problems with both successful and failed rollouts are retained and combined with 200 verified teacher-generated problems. Training is conducted on 4 NVIDIA H100 GPUs. Each round performs 15 steps with a batch size of 64 and 8 fresh on-policy responses per prompt, using a learning rate of $10^{-6}$ and a KL coefficient of $10^{-3}$. For evaluation across all benchmarks, we use a temperature of $0.6$, top-$p=0.95$, and top-$k=20$. Detailed settings for the maximum prompt and response lengths are provided in Appendix~\ref{appendix:sequence}.

\subsection{Main Results}
\label{sec:main-results}

\paragraph{RQ1: Does competence-aware construction improve on-policy post-training?}
To examine how task selection shapes on-policy post-training, we compare three strategies for constructing the active training pool, as illustrated in Figure~\ref{fig:filtering-strategies}(a). \textit{No Filtering} retains the entire cumulative pool; \textit{Keep All Wrong} removes mastered tasks but keeps both mixed-outcome and all-fail tasks; and \textit{Boundary selection} retains only mixed-outcome tasks. 

To characterize how the three task-filtering strategies reshape the training process, we jointly analyze the round-wise active training-pool sizes in Table~\ref{tab:round-wise_training_pool}, the corresponding pool composition in Figure~\ref{fig:training_pool_composition}, and the validation and reward trajectories in Figure~\ref{fig:scores_and_rewards}. The following observations are drawn from these complementary views of the training data and optimization dynamics:

\begin{enumerate}[leftmargin=0.5cm,label=\arabic*),itemsep=1pt,topsep=2pt]
    \item \textit{Progressive pool refinement.} The number of all-pass problems increases from 1487 to 2380, indicating that the student masters a growing set of tasks over training.
    \item \textit{A more informative optimization signal.} After the round-0 warm-up, \textit{Boundary Selection} attains higher reward levels overall. This pattern indicates that mixed-outcome tasks provide a denser training signal and is consistent with the stronger downstream performance for competence-aware training.
    \item \textit{Validation improvement with checkpoint control.} Under \textit{Boundary Selection}, the average pass@1 across the three validation benchmarks generally improves over rounds, as shown in Figure~\ref{fig:scores_and_rewards}(a). The regression at round 2 triggers checkpoint rejection and rollback to the previous best model.
\end{enumerate}

Overall, competence-aware filtering promotes broader task mastery and improves validation performance in on-policy post-training by aligning the training pool with the student's evolving competence.

\begin{figure*}[!b]
    \centering
    \includegraphics[width=0.9\textwidth]{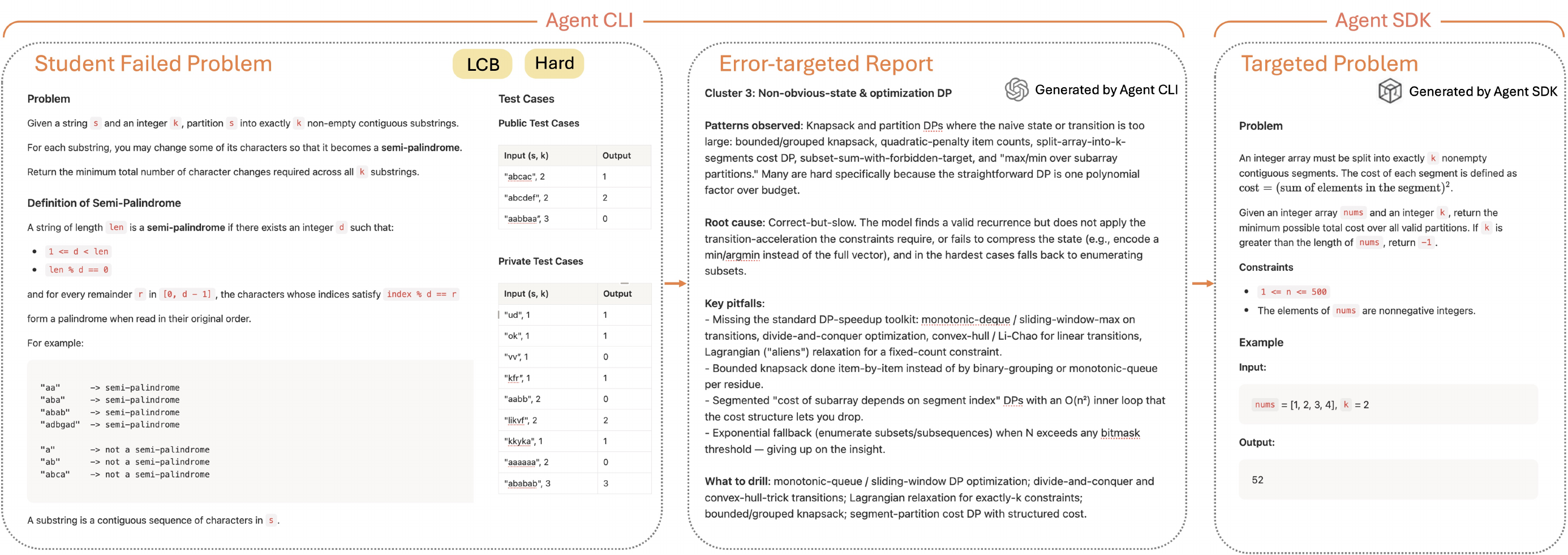}
    \caption{Error-targeted problem generation pipelines.}
    \label{fig:targeted_vs_untargeted}
\end{figure*}
\begin{figure*}[!t]
    \centering
    \includegraphics[width=0.9\textwidth]{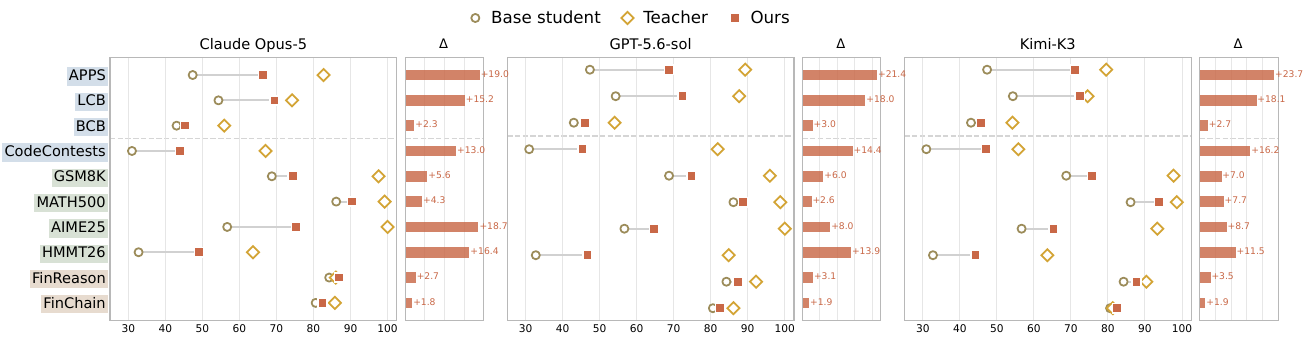}
    \caption{Cross-domain performances of base model, teachers, and trained students across code, math, and finance benchmarks. Each panel corresponds to a different teacher.}
    \label{fig:teacher-student-profiles}
\end{figure*}

\paragraph{RQ2: How does Error-targeted Generation Complement Boundary Selection?}
To examine what generation contributes beyond boundary selection, we compare GRPO training with boundary selection under three settings: no generation, untargeted generation, and error-targeted generation. Figure~\ref{fig:filtering-strategies}(b) contrasts \textit{Competence-aware Training}, which trains on selected mixed-outcome tasks, with \textit{Competence-aware Training + Teacher Targeted Generation}, which augments the selected pool with verified problems generated by a teacher model from reports of the student's errors. Untargeted generation serves as an additional control to separate the contribution of error targeting from that of adding generated problems.

Our \textit{targeted generation} pipeline separates error diagnosis from problem generation. Agent CLI summarizes the reasoning or algorithmic weaknesses revealed by the student’s failed problems into an error-cause report. An isolated Agent SDK then generates new problems conditioned solely on this report, without access to the original problem instances, and the verified problems are added to the training pool as targeted practice. For comparison, \textit{untargeted generation} omits error analysis and generates problems using only general task-generation instructions, without access to failed problems or error-cause reports. The generated problems undergo the same verification procedure and are added in the same quantity into the training pool.

To assess whether generated practice must remain aligned with the student's current capability gaps, we also introduce \textsc{CASE}-\textit{shuffle-report}, which randomly reassigns report-conditioned task batches across adaptive rounds. This intervention breaks the correspondence between each round's error profile and the practice used in the following round.

\begin{table*}[!htb]
    \centering
    \caption{Boundary selected training versus teacher-targeted generation. All generation-enabled variants use \texttt{GPT-5.6 Sol} as the teacher. Results are reported as mean pass@1 over five runs.}
    \label{tab:grpo_dapo}
    \setlength{\tabcolsep}{3.5pt}
    \renewcommand{\arraystretch}{1.08}
    \resizebox{\linewidth}{!}{
        \begin{tabular}{llll|ccc|ccccccccc}
            \toprule
            \textbf{Pipeline} & \textbf{Filtering} & \textbf{Teacher Gen.} & \textbf{Training Pool Data} & APPS & LCB & BCB & CodeCont. & GSM8K & MATH500 & AIME25 & AIME24 & HMMT26 & HMMT25 & FinReason & FinChain \\
            \midrule
            \rowcolor{gray!15}
            \multicolumn{4}{c|}{Qwen-3.5-9B (base)} & 47.35 & 54.31 & 43.00 & 30.94 & 68.73 & 86.12 & 56.67 & 63.33 & 32.73 & 46.67 & 84.23 & 80.58 \\
            \addlinespace[2pt]
            \hline
            \addlinespace[2pt]
            
            \multirow{4}{*}{GRPO} 
            & No Filtering & None & APPS & 59.02 & 66.35 & 45.35 & 39.49 & 69.60 & 88.60 & 43.33 & 60.00 & \underline{45.45} & 46.67 & 84.05 & 81.38 \\ 
            & Keep All Wrong & None & APPS & 63.66 & 68.89 & 43.86 & 38.04 & 70.05 & 88.00 & \underline{63.33} & 66.67 & 42.42 & 43.33 & 84.72 & 81.28 \\ 
            & Boundary Selection & None & APPS & 66.80 & 68.25 & 43.51 & 39.49 & 69.14 & 90.40 & 53.33 & 70.00 & 30.30 & \underline{60.00} & 83.91 & 81.48 \\ 
            & Boundary Selection\textsuperscript{*} & Untargeted & APPS + generated & 67.24 & \underline{71.00} & 45.26 & 40.94 & 72.63 & 93.80 & 60.00 & 70.00 & \underline{45.45} & 56.67 & 84.18 & 82.14 \\ 
            
            \addlinespace[2pt]
            \hline
            \addlinespace[2pt]
            
            \multirow{3}{*}{DAPO}
            & Dynamic Sampling\textsuperscript{$\dagger$} & None & APPS & 67.32 & 66.94 & 45.68 & 42.83 & 72.33 & 93.64 & 61.33 & 68.67 & 39.39 & 56.67 & 83.74 & 81.74 \\
            & Dynamic Sampling & Untargeted & APPS + generated & 67.27 & 70.71 & 45.33 & 43.26 & 74.12 & \underline{94.04} & 56.67 & \underline{70.67} & 39.39 & 56.67 & \underline{84.97} & \underline{82.50} \\
            & Dynamic Sampling & Error-targeted & APPS + generated & \underline{67.42} & 69.06 & \underline{46.09} & \underline{43.55} & \underline{74.50} & 93.32 & 57.33 & 67.33 & \underline{45.45} & 53.33 & 84.76 & 82.14 \\
            
            \addlinespace[2pt]
            \hline
            \addlinespace[2pt]
            
            \multirow{4}{*}{\textbf{\textsc{CASE}}} 
            & No Filtering & Error-targeted & APPS + generated & 67.28 & 69.31 & 45.28 & 41.59 & 72.92 & \textbf{94.92} & 60.00 & 68.00 & 44.85 & 52.00 & 86.53 & \textbf{82.62} \\
            & Keep All Wrong & Error-targeted & APPS + generated & 66.76 & 71.28 & 45.53 & 41.74 & 73.60 & 89.68 & 60.67 & 70.00 & 37.58 & 50.00 & \textbf{87.53} & 81.97 \\
            & Boundary Selection & Error-targeted & APPS + generated & \textbf{68.76} & \textbf{72.36} & \textbf{45.96} & \textbf{45.36} & \textbf{74.77} & 88.76 & \textbf{64.67} & \textbf{72.00} & \textbf{46.67} & 56.67 & 87.30 & 82.52 \\

            & Boundary Selection & Error-targeted & \textit{Shuffle-report} & 68.04 & 71.24 & 45.25 & 42.32& 73.48	& 90.40	& \textbf{64.67}	& 70.67	& 44.85	& 56.67	& 86.55	& 82.38 \\
            
            \bottomrule
        \end{tabular}
    }

    \begin{tablenotes}
        \scriptsize
        \item [] \textsuperscript{*} GRPO with error-targeted generation is reported as CASE with boundary selection filtering strategy.
        \item [] \textsuperscript{$\dagger$} DAPO does not apply additional filtering, as dynamic sampling is already built into its training procedure.
    \end{tablenotes}
    
\end{table*}

Table~\ref{tab:grpo_dapo} examines whether the gains arise from boundary selection, training-pool expansion, error targeting, or the temporal alignment of generated tasks. We use GRPO as the basic on-policy training pipeline and additionally compare with DAPO to distinguish targeted generation from stronger adaptive sampling. We observe following four findings:

\begin{enumerate}[leftmargin=0.5cm,label=\arabic*),itemsep=1pt,topsep=2pt]
    \item \textit{Benefit of teacher-generated problems.} Under GRPO with boundary selection, adding teacher-generated problems improves performance even without error targeting.
    \item \textit{Error-targeted generation} generally outperforms untargeted generation, indicating that the gain comes from targeting the student's errors rather than simply adding more data.
    \item \textit{Temporal error alignment.} \textsc{CASE} consistently outperforms the \textit{shuffle-report} variant, suggesting that randomly reordering generated tasks disrupts their alignment with the student's evolving weaknesses and reduces learning effectiveness.
    \item \textit{Comparison with adaptive sampling.} \textsc{CASE} outperforms DAPO with error-targeted generation on 10 of 12 benchmarks, and adding error-targeted tasks to DAPO also improves its average performance, suggesting that the benefit comes from pairing error-targeted generation with competence-aware selection.
\end{enumerate}


\paragraph{RQ3: How does teacher choice affect the effectiveness of our method?}

Figure~\ref{fig:teacher-student-profiles} shows that the three teachers, \texttt{Claude Opus-5}, \texttt{GPT-5.6 Sol}, and \texttt{Kimi-K3}, all substantially improve the base student and, importantly, generalize beyond the training datasets to out-of-distribution (OOD) benchmarks spanning code, mathematics, and financial reasoning. The consistent gains across all three teachers indicate that our training-pool construction is robust to teacher choice rather than relying on a particular frontier model. At the same time, the magnitude of improvement varies across teachers and benchmarks, indicating that teacher choice affects how the student generalizes beyond the training distribution. This variation suggests that different teachers lead to different learned capability profiles, even though all three consistently improve the base student. Overall, the results show that our framework is robust across teacher models while still being sensitive to the characteristics of the selected teacher.

\section{Conclusion}

We present \textbf{\textsc{CASE}}, an adaptive on-policy post-training framework that combines competence-aware curriculum selection with error-targeted problem generation. Experiments show that both components provide complementary gains, outperforming generic generation and stronger adaptive sampling baselines while remaining effective across different teacher models and out-of-distribution benchmarks. These results suggest that effective on-policy post-training should adapt not only how the model learns, but also what problems it learns from.

\section*{AI Disclosure Statement}
Large language models are an integral part of our experimental methodology. Frontier LLMs are accessed through their official APIs and used as teacher models for failure diagnosis and error-targeted task generation, and the student LLMs are deployed locally and optimized through our on-policy post-training pipeline. Additionally, generative AI tools were used only for writing and language polishing. All technical content were developed and verified by the authors.

\section*{Impact Statement}
This work explores competence-aware task selection and error-targeted generation for LLM reasoning. Inspired by the teacher–student relationship, it uses students’ mistakes to guide varied, targeted exercises that reinforce understanding and promote transfer to related problems. This approach may inform adaptive LLM training, with potential applications in coding and other domains.


\section*{Reproducibility Statement}
We provide detailed implementation and experimental settings to facilitate reproducibility. The main training and evaluation setup is described in Section~\ref{sec:exp-setup}, with additional implementation details, hyperparameter configurations, and experimental settings provided in Appendix~\ref{appendix:exp}. All comparisons use consistent training and evaluation protocols, and repeated experiments are conducted with 5 independent seeds. The source code, teacher-agent prompts, and configuration files are available in the repository \url{https://github.com/ElaineZhao92/CASE}.


\newpage
\bibliography{main}
\bibliographystyle{icml2027}

\newpage
\onecolumn
\appendix
\clearpage
\appendix
\appendixpage

\renewcommand\theequation{\Alph{section}.\arabic{equation}}
\renewcommand\thefigure{\Alph{section}.\arabic{figure}}
\renewcommand\thetable{\Alph{section}.\arabic{table}}
\renewcommand{\thesection}{\Alph{section}}
\renewcommand{\thesubsection}{\Alph{section}.\arabic{subsection}}



\section{Experimental Details}
\label{appendix:exp}

\subsection{Sequence Length Analysis}
\label{appendix:sequence}

\begin{figure}[!h]
    \centering
    \includegraphics[width=\linewidth]{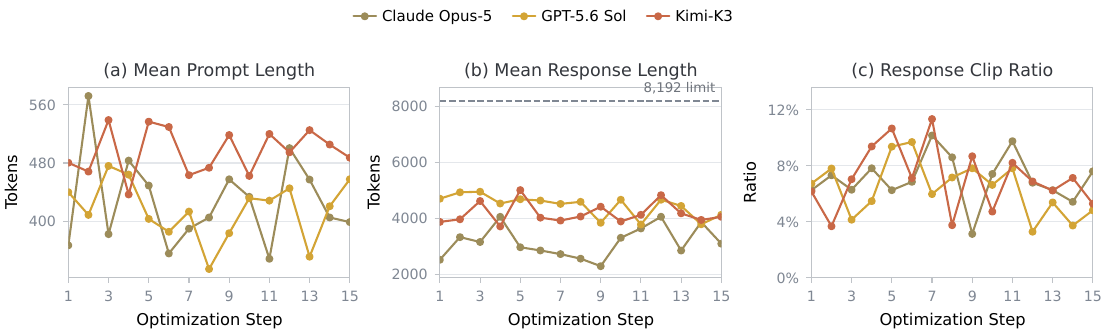}
    \caption{Mean prompt and response lengths, together with the response clipping ratio, across optimization steps in the final training round of \textsc{CASE} with \texttt{Claude Opus-5}, \texttt{GPT-5.6 Sol}, and \texttt{Kimi-K3} as teachers.}
    \label{fig:prompt_response_length}
\end{figure}

During training, the maximum prompt and response lengths are set to 4,096 and 8,192 tokens, respectively. Figure~\ref{fig:prompt_response_length} reports the mean prompt and response lengths across optimization steps for the full \textsc{CASE} pipeline with different teacher models. Prompt lengths remain relatively stable and substantially below the 4,096-token limit across all three teachers. Response lengths are longer but likewise remain below the 8,192-token training budget on average, with no systematic increase toward the limit over the course of optimization. These results suggest that the chosen sequence limits provide sufficient headroom for typical training trajectories.

\subsection{Detailed Experiment Results}
\begin{table*}[!ht]
\centering
\caption{Robustness across five repeated training runs. Results are reported as mean Pass@1 ± standard deviation.}
\label{tab:repeated_runs}

\renewcommand{\arraystretch}{1.10}
\setlength{\tabcolsep}{3.6pt}

\begin{threeparttable}

\resizebox{\textwidth}{!}{
\begin{tabular}{l|c|ccc|ccc|ccc}
\toprule

\multirow{2}{*}{\textbf{Benchmark}} &\multirow{3}{*}{\makecell{\textbf{Base} \\ \texttt{Qwen-3.5-9B}}} & \multicolumn{3}{c|}{\textbf{\textsc{CASE}} with \texttt{Claude Opus-5}} & \multicolumn{3}{c|}{\textbf{\textsc{CASE}} with \texttt{GPT-5.6 Sol}} & \multicolumn{3}{c}{\textbf{\textsc{CASE}} with \texttt{Kimi-K3}} \\

\cmidrule(lr){3-5}
\cmidrule(lr){6-8}
\cmidrule(lr){9-11}

& & No Filtering & Keep All Wrong & Boundary Selection & No Filtering & Keep All Wrong & Boundary Selection & No Filtering & Keep All Wrong & Boundary Selection \\

\midrule


\multicolumn{11}{c}{\textit{Validation Benchmarks}} \\
\midrule

APPS
& 47.35 ± \scriptsize{0.68}
& 60.12 ± \scriptsize{0.47} & 66.97 ± \scriptsize{\scriptsize{0.37}} & 66.33 ± \scriptsize{0.33} & 67.28 ± \scriptsize{0.57} & 66.76 ± \scriptsize{0.70} & 68.75 ± \scriptsize{0.73} & 64.59 ± \scriptsize{0.25} & 62.48 ± \scriptsize{0.25} & 71.10 ± \scriptsize{0.23} \\

LCB
& 54.31 ± \scriptsize{1.89}
& 63.37 ± \scriptsize{0.61} & 71.68 ± \scriptsize{0.60} & 69.48 ± \scriptsize{0.45} & 69.31 ± \scriptsize{0.62} & 71.28 ± \scriptsize{0.43} & 72.36 ± \scriptsize{0.62} & 69.19 ± \scriptsize{0.40} & 67.79 ± \scriptsize{1.09} & 72.40 ± \scriptsize{0.34} \\

BCB
& 43.00 ± \scriptsize{1.36}
& 44.56 ± \scriptsize{1.02} & 46.16 ± \scriptsize{0.45} & 45.32 ± \scriptsize{1.00} & 45.28 ± \scriptsize{0.70} & 45.53 ± \scriptsize{0.49} & 45.96 ± \scriptsize{0.55} & 45.12 ± \scriptsize{0.78} & 45.04 ± \scriptsize{0.31} & 45.67 ± \scriptsize{0.77} \\

\midrule


\multicolumn{11}{c}{\textit{Out-of-Distribution Test Benchmarks}} \\
\midrule

CodeCont. 
& 30.94 ± \scriptsize{2.93}
& 41.29 ± \scriptsize{1.59} & 40.58 ± \scriptsize{1.43} & 43.91 ± \scriptsize{0.97} & 41.59 ± \scriptsize{1.34} & 41.74 ± \scriptsize{1.89} & 45.36 ± \scriptsize{1.24} & 43.45 ± \scriptsize{1.59} & 41.30 ± \scriptsize{0.35} & 47.10 ± \scriptsize{0.68} \\

GSM8K
& 68.73 ± \scriptsize{0.43}
& 71.04 ± \scriptsize{1.36} & 69.37 ± \scriptsize{1.28} & 74.37 ± \scriptsize{0.98} & 72.92 ± \scriptsize{0.88} & 73.60 ± \scriptsize{1.01} & 74.77 ± \scriptsize{1.31} & 76.09 ± \scriptsize{0.74} & 71.78 ± \scriptsize{0.97} & 75.72 ± \scriptsize{0.83} \\

MATH500
& 86.12 ± \scriptsize{1.35}
& 88.24 ± \scriptsize{2.15} & 88.04 ± \scriptsize{1.80} & 90.44 ± \scriptsize{1.45} & 94.92 ± \scriptsize{0.18} & 89.68 ± \scriptsize{1.49} & 88.76 ± \scriptsize{1.06} & 91.84 ± \scriptsize{1.32} & 90.64 ± \scriptsize{1.11} & 93.84 ± \scriptsize{0.78} \\

AIME25
& 56.67 ± \scriptsize{4.71}
& 66.00 ± \scriptsize{2.36} & 60.67 ± \scriptsize{4.94} & 75.33 ± \scriptsize{5.58} & 60.00 ± \scriptsize{8.50} & 60.67 ± \scriptsize{7.96} & 64.67 ± \scriptsize{5.06} & 62.00 ± \scriptsize{8.37} & 61.33 ± \scriptsize{1.83} & 65.33 ± \scriptsize{1.83} \\

AIME24
& 63.33 ± \scriptsize{1.49}
& 55.33 ± \scriptsize{2.98} & 67.33 ± \scriptsize{1.49} & 67.33 ± \scriptsize{2.79} & 68.00 ± \scriptsize{5.06} & 70.00 ± \scriptsize{4.08} & 72.00 ± \scriptsize{8.03} & 72.67 ± \scriptsize{1.49} & 72.00 ± \scriptsize{3.80} & 72.00 ± \scriptsize{6.91} \\

HMMT26
& 32.73 ± \scriptsize{5.42}
& 37.58 ± \scriptsize{3.46} & 40.61 ± \scriptsize{5.50} & 49.09 ± \scriptsize{3.95} & 44.85 ± \scriptsize{2.54} & 37.58 ± \scriptsize{4.07} & 46.67 ± \scriptsize{4.07} & 43.03 ± \scriptsize{5.42} & 40.61 ± \scriptsize{5.91} & 44.24 ± \scriptsize{5.50} \\

HMMT25
& 46.67 ± \scriptsize{5.77}
& 48.00 ± \scriptsize{5.58} & 46.67 ± \scriptsize{6.24} & 48.67 ± \scriptsize{2.98} & 52.00 ± \scriptsize{6.91} & 50.00 ± \scriptsize{7.82} & 56.67 ± \scriptsize{5.27} & 52.67 ± \scriptsize{7.23} & 51.33 ± \scriptsize{5.58} & 52.00 ± \scriptsize{4.47} \\

FinReasoning
& 84.23 ± \scriptsize{0.43}
& 86.56 ± \scriptsize{0.48} & 86.77 ± \scriptsize{0.36} & 86.92 ± \scriptsize{0.31} & 86.53 ± \scriptsize{0.28} & 87.53 ± \scriptsize{0.35} & 87.30 ± \scriptsize{0.25} & 86.99 ± \scriptsize{0.49} & 86.80 ± \scriptsize{0.22} & 87.75 ± \scriptsize{0.38} \\

FinChain
& 80.58 ± \scriptsize{0.40}
& 81.61 ± \scriptsize{0.58} & 81.33 ± \scriptsize{0.17} & 82.37 ± \scriptsize{0.37} & 82.62 ± \scriptsize{0.13} & 81.97 ± \scriptsize{0.05} & 82.52 ± \scriptsize{0.35} & 81.94 ± \scriptsize{0.18} & 81.67 ± \scriptsize{0.32} & 82.46 ± \scriptsize{0.22} \\

\midrule

\multicolumn{2}{l|}{\textbf{Avg. Improvement (test)}}
& +2.85 & +3.49 & +7.60
& +5.94 & +4.75 & +7.64
& +6.74 & +5.27 & +7.83
\\

\multicolumn{2}{l|}{\textbf{Avg. Improvement (validation + test)}}
& +4.09 & +5.96 & +8.74
& +7.55 & +6.81 & +9.26
& +7.91 & +6.51 & +9.58 \\

\multicolumn{2}{l|}{\textbf{OOD Win Rate}}
 & 8/9 & 8/9 & \textbf{9/9} & 8/9 & \textbf{9/9} & \textbf{9/9} & \textbf{9/9} & \textbf{9/9} & \textbf{9/9} \\

\bottomrule
\end{tabular}
}

\begin{tablenotes}
\scriptsize
\item
Results are reported as mean Pass@1 ± standard deviation over independent training runs.
\item
Avg. Improvement denotes the macro-average Pass@1 improvement over Qwen-3.5-9B (base) across all twelve benchmarks.
\end{tablenotes}

\end{threeparttable}
\end{table*}

\begin{table*}[!ht]
\begingroup
\centering
\caption{Performance of GRPO, DAPO, and \textsc{CASE} variants across validation and OOD benchmarks. Results are reported over five independent runs.}
\label{tab:repeated_runs_ablations}

\renewcommand{\arraystretch}{1.10}
\setlength{\tabcolsep}{3.2pt}

\begin{threeparttable}
\resizebox{\textwidth}{!}{
\begin{tabular}{l|cccc|ccc|cccc}
\toprule
\multirow{2}{*}{\textbf{Benchmark}}
& \multicolumn{4}{c|}{\textbf{GRPO}}
& \multicolumn{3}{c|}{\textbf{DAPO}}
& \multicolumn{4}{c}{\textbf{\textsc{CASE}}} \\
\cmidrule(lr){2-5}\cmidrule(lr){6-8}\cmidrule(lr){9-12}
& \makecell{No \\ Filtering}
& \makecell{Keep All \\ Wrong}
& \makecell{Boundary \\ Selection}
& \makecell{Boundary + \\ Untargeted}
& None
& Untargeted
& \makecell{Error- \\ targeted}
& \makecell{No \\ Filtering}
& \makecell{Keep All \\ Wrong}
& \makecell{Boundary \\ Selection}
& \makecell{Shuffle- \\ report} \\
\midrule

\multicolumn{12}{c}{\textit{Validation Benchmarks}} \\
\midrule
APPS
& 59.02 ± 0.25 & 63.66 ± 0.28 & 66.80 ± 0.25 & 67.24 ± 0.29
& 67.32 ± 0.37 & 67.27 ± 0.19 & \underline{67.42 ± 0.24}
& 67.28 ± \scriptsize{0.57} & 66.76 ± \scriptsize{0.70} & \textbf{68.76 ± \scriptsize{0.73}} & 68.04 ± 0.26 \\
LCB
& 66.35 ± 0.56 & 68.89 ± 0.53 & 68.25 ± 0.56 & \underline{71.00 ± 0.64}
& 66.94 ± 0.58 & 70.71 ± 0.44 & 69.06 ± 0.53
& 69.31 ± \scriptsize{0.62} & 71.28 ± \scriptsize{0.43} & \textbf{72.36 ± \scriptsize{0.62}} & 71.24 ± 0.79 \\
BCB
& 45.35 ± 0.52 & 43.86 ± 0.55 & 43.51 ± 0.51 & 45.26 ± 0.54
& 45.68 ± 0.17 & 45.33 ± 0.53 & \underline{46.09 ± 0.65}
& 45.28 ± \scriptsize{0.70} & 45.53 ± \scriptsize{0.49} & \textbf{45.96 ± \scriptsize{0.55}} & 45.25 ± 0.70 \\

\midrule
\multicolumn{12}{c}{\textit{Out-of-Distribution Test Benchmarks}} \\
\midrule
CodeCont.
& 39.49 ± 0.81 & 38.04 ± 0.81 & 39.49 ± 0.92 & 40.94 ± 0.99
& 42.83 ± 0.70 & 43.26 ± 0.75 & \underline{43.55 ± 1.34}
& 41.59 ± \scriptsize{1.34} & 41.74 ± \scriptsize{1.89} & \textbf{45.36 ± \scriptsize{1.24}} & 42.32 ± 0.54 \\
GSM8K
& 69.60 ± 0.54 & 70.05 ± 0.49 & 69.14 ± 0.55 & 72.63 ± 0.63
& 72.33 ± 0.46 & 74.12 ± 0.56 & \underline{74.50 ± 0.87}
& 72.92 ± \scriptsize{0.88} & 73.60 ± \scriptsize{1.01} & \textbf{74.77 ± \scriptsize{1.31}} & 73.48 ± 0.30 \\
MATH500
& 88.60 ± 0.73 & 88.00 ± 1.02 & 90.40 ± 0.81 & 93.80 ± 0.71
& 93.64 ± 1.53 & \underline{94.04 ± 0.61} & 93.32 ± 1.83
& \textbf{94.92 ± \scriptsize{0.18}} & 89.68 ± \scriptsize{1.49} & 88.76 ± \scriptsize{1.06} & 90.40 ± 1.73 \\
AIME25
& 43.33 ± 2.36 & \underline{63.33 ± 4.08} & 53.33 ± 4.08 & 60.00 ± 2.36
& 61.33 ± 3.80 & 56.67 ± 3.33 & 57.33 ± 4.35
& 60.00 ± \scriptsize{8.50} & 60.67 ± \scriptsize{7.96} & \textbf{64.67 ± \scriptsize{5.06}} & \textbf{64.67 ± 4.47} \\
AIME24
& 60.00 ± 2.36 & 66.67 ± 3.33 & 70.00 ± 4.71 & 70.00 ± 3.33
& 68.67 ± 2.98 & \underline{70.67 ± 2.79} & 67.33 ± 2.79
& 68.00 ± \scriptsize{5.06} & 70.00 ± \scriptsize{4.08} & \textbf{72.00 ± \scriptsize{8.03}} & 70.67 ± 4.35 \\
HMMT26
& \underline{45.45 ± 2.14} & 42.42 ± 2.14 & 30.30 ± 5.25 & \underline{45.45 ± 3.71}
& 39.39 ± 4.29 & 39.39 ± 3.03 & \underline{45.45 ± 6.06}
& 44.85 ± \scriptsize{2.54} & 37.58 ± \scriptsize{4.07} & \textbf{46.67 ± \scriptsize{4.07}} & 44.85 ± 1.36 \\
HMMT25
& 46.67 ± 2.36 & 43.33 ± 2.36 & \underline{60.00 ± 3.33} & 56.67 ± 3.33
& 56.67 ± 3.33 & 56.67 ± 3.33 & 53.33 ± 6.24
& 52.00 ± \scriptsize{6.91} & 50.00 ± \scriptsize{7.82} & 56.67 ± \scriptsize{5.27} & 56.67 ± 4.71 \\
FinReasoning
& 84.05 ± 0.32 & 84.72 ± 0.56 & 83.91 ± 0.39 & 84.18 ± 0.42
& 83.74 ± 0.46 & \underline{84.97 ± 0.59} & 84.76 ± 0.37
& 86.53 ± \scriptsize{0.28} & \textbf{87.53 ± \scriptsize{0.35}} & 87.30 ± \scriptsize{0.25} & 86.55 ± 0.92 \\
FinChain
& 81.38 ± 0.33 & 81.28 ± 0.28 & 81.48 ± 0.30 & 82.14 ± 0.35
& 81.74 ± 0.23 & \underline{82.50 ± 0.38} & 82.14 ± 0.24
& \textbf{82.62 ± \scriptsize{0.13}} & 81.97 ± \scriptsize{0.05} & 82.52 ± \scriptsize{0.35} & 82.38 ± 0.49 \\

\midrule
\multicolumn{1}{l|}{\textbf{Avg. Improv.}} & +0.95 & +3.09 & +3.12 & +6.20 & +5.59 & +5.81 & +5.75 & +5.94 & +4.75 & +7.64 & +6.89 \\

\multicolumn{1}{l|}{\textbf{OOD Win Rate}} & 5/9 & 8/9 & 6/9 & 8/9 & 8/9 & 8/9 & 8/9 & \textbf{9/9} & \textbf{9/9} & \textbf{9/9} & \textbf{9/9} \\

\bottomrule
\end{tabular}
}

\begin{tablenotes}
\scriptsize
\item Avg. Improvement denotes the macro-average Pass@1 improvement over Qwen-3.5-9B (base) across the nine OOD benchmarks.
\end{tablenotes}
\end{threeparttable}
\endgroup
\end{table*}

We repeat each training configuration five times with independent random seeds, while keeping all model, optimization, and evaluation hyperparameters fixed. We report the mean and standard deviation of Pass@1 across the five runs. The results show that the gains of \textbf{\textsc{CASE}} are stable across repeated runs and consistent across different teacher models. Boundary Selection is the most reliable configuration, achieving the strongest overall improvement while also improving over the base model on all OOD benchmarks for every teacher. By contrast, \textit{No Filtering} and \textit{Keep All Wrong} also yield clear gains, but their improvements are less uniform across benchmarks. The low variance observed on most benchmarks further indicates that the improvements are not driven by isolated random runs. The larger variance on AIME and HMMT is mainly due to their small benchmark sizes, with only around 30 problems, so a few changed outcomes can noticeably affect results.

\subsection{Additional RQ4: How do existing closed-loop training methods compare with \textsc{CASE}?}
\label{appendix:rq4}

Since SOAR, SPADE, and SENTINEL were originally developed for different task settings, we adapt them to the reasoning setting but preserving their core mechanisms where compatible with our experimental setup. All methods initialize from the same student model, use \texttt{GPT-5.6 Sol} for their teacher-side components, and use APPS-train as the sole initial training dataset. For SOAR, black-box API access prevents teacher optimization, so we retain its student-improvement-based curriculum evaluation and promotion mechanisms while training only the student. SPADE uses hint-based regret to guide task selection, and SENTINEL retains failure diagnose, task generation and buffering. 

Table~\ref{tab:exp_rq4} shows that SOAR achieves relatively high average OOD performance among the three adapted baselines. This may reflect its use of measured student improvement to evaluate curricula, linking subsequent curriculum decisions to the learning value of generated practice. \textsc{CASE} with Boundary Selection further connects task selection with targeted generation: mixed-outcome rollouts identify existing problems that provide informative training signals, while error reports guide new exercises toward recurring weaknesses. Reassessing the accumulated pool across rounds allows task selection to track the student's changing competence. These results suggest that \textsc{CASE} benefits from jointly adapting task selection and task generation to the student's evolving competence, keeping training focused on both currently learnable tasks and unresolved capability gaps.

\begin{table*}[!h]
\centering
\caption{Pass@1 comparison of adapted closed-loop training frameworks and CASE variants. Mean over 5 independent runs.}
\renewcommand{\arraystretch}{1.1}
\setlength{\tabcolsep}{5pt}
\begin{threeparttable}
\resizebox{1.0\textwidth}{!}{
\begin{tabular}{l|ccccccccc}
\hline
\addlinespace[2pt]
    \textbf{Models} & \textbf{CodeCont.} & \textbf{GSM8K} & \textbf{MATH500} & \textbf{AIME25} & \textbf{AIME24} & \textbf{HMMT26} & \textbf{HMMT25} & \textbf{FinReason} & \textbf{FinChain} \\
\hline
\addlinespace[1pt]
SOAR~\citep{sundaram2026teaching} & 39.06 & 71.49 & 90.40 & 62.67 & 60.67 & 34.55 & 47.33 & 86.12 & 82.03 \\
SPADE~\citep{liu2026spade}        & 40.22 & 68.67 & 87.60 & 46.67 & 52.67 & 34.55 & 42.67 & 84.17 & 80.21 \\
SENTINEL~\citep{wang2026sentinel} & 39.42 & 69.54 & 88.60 & 47.33 & 58.00 & 43.03 & 46.00 & 83.92 & 81.35 \\
\hline
\addlinespace[2pt]
\textbf{\textsc{CASE}} -w/- No Filtering & 41.59 & 72.92 & 94.92 & 60.00 & 68.00 & 44.85 & 52.00 & 86.53 & 82.62 \\
\textbf{\textsc{CASE}} -w/- Keep All Wrong & 41.74 & 73.60 & 89.68 & 60.67 & 70.00 & 37.58 & 50.00 & 87.53 & 81.97 \\
\textbf{\textsc{CASE}} -w/- Boundary Selection & 45.36 & 74.77 & 88.76 & 64.67 & 72.00 & 46.67 & 56.67 & 87.30 & 82.52 \\
\addlinespace[2pt]
\hline
\end{tabular}
}

\end{threeparttable}
\label{tab:exp_rq4}
\end{table*}

\section{Teacher Skill Structure and Generation Protocol}

\subsection{Core Skill Specification}
\label{app:teacher_skill}

The teacher model is instantiated with a structured skill package that specifies how training problems should be analyzed and generated. Rather than relying on a single prompt, the package separates the core generation instructions from examples, supporting references, auxiliary resources, and executable scripts. This modular organization allows the teacher to follow a consistent generation protocol while accessing additional guidance only when needed.

\begin{tcolorbox}[
    colback=gray!10,
    colframe=gray!50,
    boxrule=0.5pt,
    arc=2mm,
    outer arc=2mm,
    left=6pt,
    right=6pt,
    top=6pt,
    bottom=6pt,
    boxsep=0pt,
]
\begin{forest}
for tree={
    font=\ttfamily\scriptsize,
    grow'=0,
    text=black,
    child anchor=west,
    parent anchor=south,
    anchor=west,
    calign=first,
    inner xsep=2pt,
    inner ysep=1pt,
    l sep=9pt,
    s sep=2pt,
    edge={gray!55, line width=0.35pt},
}
[.claude/skills/teacher/
    [SKILL.md]
    [examples/
        [examples.md]
    ]
    [references/
        [reference.md]
    ]
    [resources/
        [resources.md]
    ]
    [scripts/
        [allocate.py]
        [claude\_code\_agent.py]
        [kimi\_agent.py]
        [monitor.sh]
        [openai\_agent.py]
        [verify.py]
    ]
]
\end{forest}
\end{tcolorbox}

\texttt{SKILL.md} serves as the entry point of the teacher skill and defines the overall generation protocol, including the teacher's role, the expected workflow, output requirements, and constraints on problem construction. The remaining components provide additional information that can be consulted during different stages of this workflow.

The \texttt{examples/examples.md} file provides representative problem-generation examples for different test types. In particular, it demonstrates how the problem statement, entry point, input/output interface, and executable test cases should be organized under each evaluation format. These examples are used as protocol and formatting guidance for the teacher, rather than as evidence or source problems for error-targeted generation.

The \texttt{references/reference.md} file collects reusable reference information required by the generation procedure. Separating this material from the core skill keeps \texttt{SKILL.md} concise while allowing the teacher to consult detailed specifications when needed during problem construction.

The \texttt{resources/resources.md} file describes auxiliary resources available to the teacher during generation. These resources complement the generation instructions and references by providing additional support for carrying out the task, while remaining separate from the core generation protocol.

Finally, the \texttt{scripts/} directory operationalizes the skill package, including utilities for invoking different teacher models, allocating generation jobs, monitoring execution, and verifying generated outputs. These scripts implement the execution layer and do not themselves define the semantic content of the generation protocol.

\begin{tcolorbox}[
    casebox,
    title={Excerpt from \texttt{SKILL.md}: Skill Description}
]
\begin{Verbatim}[
    fontsize=\scriptsize,
    breaklines=true,
    breakanywhere=true
]
name: teacher
description: >-
   Teacher-guided adaptive curriculum loop for on-policy post-training, supporting Claude Opus-5, GPT-5.6 Sol, and Kimi-K3 as interchangeable teacher models. A persistent monitor tracks round artifacts and emits one of three events (NEED_ANALYSIS / NEED_PROBLEMS / NEED_LAUNCH), corresponding to analyzing student failures, generating and self-verifying targeted training problems, or launching the next training round. Each completed round produces new evaluation artifacts that determine the next stage of the loop, and the process continues until MAX_ROUND is reached.

   Trigger when the monitor fires an event, or when the user asks to start/continue/monitor the teacher loop.
---
\end{Verbatim}
\end{tcolorbox}

The skill further separates the overall workflow into two roles with different responsibilities and access privileges. \textbf{Agent CLI} acts as the orchestrator: it monitors round states, analyzes student failures, and produces sanitized error reports. \textbf{Agent SDK} is the isolated problem-authoring module: it receives only these sanitized reports and the generation guidance, and never accesses the original failed evaluation problems. This separation establishes the \textit{anti-leak} boundary between failure diagnosis and targeted problem generation.

\begin{tcolorbox}[
    casebox,
    title={Excerpt from \texttt{SKILL.md}: Module Separation}
]
\begin{Verbatim}[
    fontsize=\scriptsize,
    breaklines=true,
    breakanywhere=true
]
1. **Agent CLI (the orchestrator)** This skill, driven by the main CLI + the monitor. It analyses failures into sanitised error reports (Fn 1), spawns the SDK worker to author problems (Fn 2), and launches GRPO training (Fn 3). The launched round trains, evaluates, and writes `failures.json` / `results.tsv` / `best.json` itself (auto chain/revert), so there is **no separate record step**.

2. **Agent SDK (the problem author)**, Claude Code SDK by default, or `--backend openai` / `--backend kimi`. An **isolated** worker the agent spawns. It only ever receives the parameters the agent passes it, the three **sanitised** error-report paths, the examples-template path, and the per-benchmark count, authors + self-verifies problems in its own context, and writes `claude_problems.json`. **It must never see `failures.json`** (which holds the held-out validation problems): turning failures into category-level reports is the agent's job, so the worker only ever drills sanitised categories. This is the anti-leak boundary.

\end{Verbatim}
\end{tcolorbox}

\paragraph{Three teacher functions.}
Based on this separation of responsibilities, the teacher workflow is organized into three functions: failure analysis, targeted problem authoring and verification, and launch of the next training round. Table~\ref{tab:teacher_skill_functions} summarizes the files and resources associated with each function.

\begin{table}[t]
\centering
\small
\caption{The three functions defined by the teacher skill.}
\begin{tabular}{p{0.18\linewidth}p{0.18\linewidth}p{0.52\linewidth}}
\toprule
\textbf{Function} & \textbf{Trigger} & \textbf{Role} \\
\midrule

Fn 1: Analyse
& \texttt{NEED\_ANALYSIS}
& Cluster student failures by benchmark and convert them into sanitized
error reports describing recurring capability gaps. \\

Fn 2: Author \& Verify
& \texttt{NEED\_PROBLEMS}
& Use the isolated authoring worker to generate new targeted problems
from the sanitized reports and verify the resulting problems. \\

Fn 3: Launch
& \texttt{NEED\_LAUNCH}
& Launch the next GRPO round, including training, evaluation, and
persistence of the resulting round artifacts. \\

\bottomrule
\end{tabular}
\label{tab:teacher_skill_functions}
\end{table}

\paragraph{State transition.}
These functions are not invoked independently. Instead, a persistent monitor determines which function should execute next according to the artifacts already produced in the current round. Each completed function therefore changes the observable state of the workflow and triggers the next stage.

\begin{tcolorbox}[
    casebox,
    title={One Full Teacher-guided Round (one loop)}
]
\begin{Verbatim}[
    fontsize=\scriptsize,
    breaklines=true,
    breakanywhere=true,
    breaksymbolleft={},
    breakindent=1.5em
]
LAUNCH a round (Fn 3)
  -> RUN run_round_mix.sh trains + evaluates + writes round_XX/{failures.json, a results.tsv row, best.json}, and auto chain/reverts the init model
  -> ANALYSE round_XX/failures.json -> {apps,lcb,bcb}_errors.md           (Fn 1)
  -> AUTHOR via the SDK worker      -> round_{XX+1}/claude_problems.json  (Fn 2)
  -> LOOP for round_{XX+1}, until MAX_ROUND rounds have evaluated
\end{Verbatim}
\end{tcolorbox}


These instructions define the semantic generation protocol: the teacher first identifies the capability targeted by the diagnostic artifact, constructs a new problem exercising that capability, and returns it in a format compatible with the downstream execution and verification pipeline.

\subsection{Problem-Generation Examples and Test-Type Guidance}
\label{app:generation_examples}
The \texttt{examples.md} file defines the problem-authoring protocol used by the teacher, specifying both a shared output schema and benchmark-specific construction rules. While all generated problems follow a common set of fields, their prompt style and test specification are adapted to the native evaluation interface of the target benchmark. We therefore distinguish two problem families below: algorithmic problems for APPS and LCB, and library-oriented problems for BCB.

\paragraph{Common problem schema.}
Regardless of test type, every authored problem contains the common fields \code{test\_type}, \code{entry\_point}, \code{problem}, \code{difficulty}, \code{question\_design\_reasoning}, and \code{solutions}. The test-specific field is then determined by the evaluation interface.

\begin{itemize}[left=0.5em]
    \item \textbf{Algorithmic problems (for APPS and LCB).}
    These benchmarks follow competitive- or interview-style problem formulations. APPS uses stdin-based evaluation, where the generated solution is a complete program that reads from standard input and prints the answer. LCB supports both stdin and functional formats; the latter evaluates a single top-level function with a fixed entry point.
    \begin{itemize}[left=0.5em]
        \item \textbf{stdin:} each problem provides \code{inputs} as a list of raw input strings. The expected outputs are automatically obtained by executing the reference solution.

        \item \textbf{functional:}
        provides \code{inputs} as argument lists rather than raw stdin strings. The verifier calls the reference function on each argument list to obtain the expected outputs.
    \end{itemize}

    \item \textbf{Library-oriented software engineering problems (for BCB).}
    BCB follows a more rigorous docstring-style specification, including explicit arguments, return behavior, imports, and a fixed function signature. It uses the \texttt{unittest} format with \code{task\_func} as the entry point.
    \begin{itemize}[left=0.5em]
        \item \textbf{unittest:}
        provides a complete \texttt{unittest.TestCase} source in the \code{test} field. The test suite may check output values, return types, error behavior, numerical tolerance, determinism, side effects, and edge cases.
    \end{itemize}
\end{itemize}

\paragraph{Problem design guidelines.}
Beyond matching the native format of each benchmark, generated problems are required to target concrete failure modes while remaining diverse in both structure and solution strategy. In particular, the teacher avoids template-like variant cloning, duplicate problems, trivial solutions that reduce to direct library calls, ambiguous specifications, and tasks with multiple entry points. Problems are constructed from category-level diagnoses rather than individual held-out prompts, ensuring that targeted generation addresses recurring capability gaps without paraphrasing evaluation examples.

\paragraph{Test construction guidelines.}
The test design is adapted to the corresponding evaluation interface. For \texttt{stdin} problems, tests include representative edge cases and require deterministic outputs. For \texttt{functional} problems, several diverse function calls are used with stable output ordering. For \texttt{unittest} problems, the test suite additionally checks both types and values, covers empty and degenerate inputs, and explicitly controls randomness through seeding or mocking when needed. These constraints help ensure that generated problems are not only syntactically valid, but also sufficiently specified and reliably executable by the downstream grader.

\subsection{Reference Specifications and Auxiliary Resources}
\label{app:teacher_resources}
Beyond the core skill instructions and problem-authoring examples, the teacher is provided with reference specifications that define the artifacts exchanged across training rounds. These references describe the structure and role of the teacher's inputs, intermediate diagnostic reports, generated outputs, and round-level evaluation records. They therefore serve as an interface contract between failure analysis, problem generation, verification, and the surrounding training pipeline.

\paragraph{Round-level artifact specification.}
The reference file first specifies the artifacts maintained for each round. The evaluated student produces \code{failures.json}, which serves as the diagnostic input to Agent CLI. Failure analysis then produces three benchmark-specific reports, \code{apps\_errors.md}, \code{lcb\_errors.md}, and \code{bcb\_errors.md}. These sanitized intermediate artifacts are subsequently consumed by Agent SDK to construct the candidate problems for the next round. In parallel, round-level evaluation statistics are persisted in \code{results.tsv} and associated checkpoint metadata.

\paragraph{Diagnostic report specification.}
The reference specification also defines the structure of the benchmark-specific error reports produced by Agent CLI. Each report groups repeated failures into capability-level clusters and records four types of diagnostic information: the recurring pattern, its likely root cause, concrete failure modes, and the capabilities that should be targeted by subsequent practice. An overall assessment summarizes the dominant weaknesses observed in the round.

A key part of this specification is the sanitisation rule. Diagnostic reports must describe algorithmic or reasoning categories rather than copying the domain, wording, or narrative of individual held-out problems. The resulting report should therefore remain meaningful as a general diagnosis of a class of failures while being non-traceable to a specific evaluation item. This constraint is what allows the report to be passed to the isolated Agent SDK without exposing the original failed problems.

\paragraph{Round-state and result references.}
The reference file further documents the round-level evaluation records used by the orchestration logic. In particular, \code{results.tsv} records benchmark performance, model initialization, and whether a round is retained as the current best checkpoint or discarded in favor of a previous round. These records are written automatically by the evaluation pipeline and are consulted by the teacher loop rather than manually modified by the teacher.

\paragraph{Auxiliary execution resources.}
Complementing these reference specifications, \texttt{resources.md} provides the execution-side information required to connect the teacher workflow to the training pipeline, such as the relevant training entry points, runtime configuration, and round-launch procedure. We separate these operational resources from the semantic authoring instructions so that the latter remain independent of implementation details.

\subsection{Error Analysis and Diagnostic Artifacts}
\label{app:error_reports}
Having introduced the diagnostic schema and sanitisation requirements, we now show a concrete error-analysis artifact produced during training. The following report was generated by \texttt{GPT-5.6 Sol} for the APPS failures in Round 03, illustrating how individual failures are abstracted into category-level patterns, root causes, and targeted practice directions without exposing the original evaluation prompts.

\begin{tcolorbox}[
    casebox,
    title={Error Analysis Report Generated by GPT-5.6 Sol --- Round 03}
]
\begin{Verbatim}
# APPS Error Analysis - Round 03

**Failures: 337 / 1000 evaluated**

---

## Cluster 1: Counting DP & Modular Combinatorics - State-Design Failures

**Patterns observed**: The single largest and most concentrated bucket (~30% of failures). Tasks ask for the number of objects satisfying a structural constraint, answered modulo a prime: tilings and covering recurrences, permutations counted by a statistic (inversions, run-length, displacement/"oddness", square-of-permutation preimages), bracket/trie enumeration, knapsack-style "number of plans" counts, inclusion-exclusion over subsets, and expected values that must be returned as a modular rational P*Q^{--1}. The common shape is a recurrence whose transition compresses an exponential object space into a small carried invariant.

**Root cause**: Conceptual. Failure to design the DP *state*, not to code a known one. The model reaches for the obvious index (position/prefix) but omits the auxiliary dimension that makes transitions Markovian (remaining "debt", parity/carry, count-of-open-groups, last-boundary color, rank within equivalence class). It also conflates *counting distinct outcomes* with *summing a quantity*, and treats expectation as a float instead of arithmetic in the modular field.

**Key pitfalls**:

- Missing a second state dimension, so overlapping subproblems are recounted or under-counted.
- Applying modulo to numerators/denominators without modular inverse; dividing under a modulus.
- Off-by-one on empty-object base cases (empty string/sequence/subset counted twice or zero times).
- No overflow control before the mod, or taking mod too late so intermediate products wrap.
- Double-counting symmetric configurations that inclusion-exclusion was supposed to cancel.

**What to drill**: linear tiling/recurrence counts; digit DP (count integers with a bit/sum property under a bound); permutation-statistic DP (inversions, runs, displacement); interval/segment repaint DP; subset-sum "number of ways" with a mod; expected-value-as-modular-rational and Grundy-free probability DP.

---

## Cluster 2: Latent-Graph Modeling & Traversal, Recognizing the Implicit Graph

**Patterns observed**: The second stubborn core (~25% of failures). No adjacency list is given; the graph must be *inferred* from a relation, same-value or arithmetic-successor edges, a doubling/modular successor map, a lowest-prime-divisor parent structure, a time/state-expanded layer graph, or an edge-orientation/reachability construction. Once built, the task is a standard traversal, SCC, Eulerian/Hamiltonian existence, bridge/2-edge-connectivity, matching, tree-DP-on-inferred-tree, or shortest/widest path.

**Root cause**: Reasoning. The model does not perform the modeling leap that turns entities+relations into vertices+edges. It attempts direct simulation or ad-hoc case analysis on the surface objects instead of recognizing an isomorphic graph problem, so it never invokes the right algorithm.

**Key pitfalls**:

- Building the wrong node set: using raw values as nodes when the state is (position, phase) or (node, residue).
- Missing implicit edges (e.g. all equal-valued items mutually adjacent) -> wrong connectivity/shortest path.
- Confusing directed vs. undirected, and orientation choices that must differ per objective (max vs. min reachability).
- Eulerian/Hamiltonian existence handled by greedy walk instead of degree-parity / construction criteria.
- Tree-DP recursion depth on large inferred trees; no iterative/explicit-stack fallback.

**What to drill**: BFS/DFS on a graph defined by a successor function or same-key edges; time-expanded/layered BFS (state = node x phase); edge-orientation for SCC/reachability; bridge and 2-edge-connectivity construction; Eulerian-path existence on a doubling map; rooted-tree DP where the tree is reconstructed from distance/parent constraints.

---

## Cluster 3: Number Theory & Modular/Digit Arithmetic

**Patterns observed**: gcd-driven recursions, divisibility and simultaneous-remainder (CRT/LCM) constructions, representations in mixed or non-decimal bases, sum/product-of-digits functions, coprime-k-th-element queries, factoring into distinct parts, and "smallest number with property X". Answers hinge on an arithmetic insight (a closed form or a fast recurrence), not on data structures.

**Root cause**: Conceptual/Reasoning. The model uses brute enumeration where a divisor-structure or digit-position argument is required, and misjudges magnitudes (values up to 10^{18} / 10^6 digits) so a per-unit loop is impossible.

**Key pitfalls**:

- Iterating to N when only $O(\sqrt{N})$ divisors or $O(log N)$ digit positions matter -> timeout.
- Forgetting that "distinct remainders 1..k" forces a factorial/LCM condition; brute-checking instead.
- Big-integer handling for arbitrary-length inputs done with fixed-width ints.
- Greedy digit/base decomposition without proving the greedy choice; corner value 0/1 and single-digit cases.

**What to drill**: gcd/step-count recurrences with fast-forward; CRT and LCM-condition construction; base-B / distinct-power-of-b representations; digit-sum and digit-product inverse problems; $O(\sqrt{N})$ factorization and divisor sieves.

---

## Cluster 4: String Reconstruction, Parsing & Suffix Structures

**Patterns observed**: Restore a hidden string/sequence from indirect evidence (sorted permutations, per-index distance sums, overlapping triples, swap witnesses, question-mark templates); palindrome partitioning / equal-length palindrome cutting; prefix=suffix occurrence counting (KMP/Z); prefix-suffix merge/compression; grammar parsing and tiny interpreters. Many are constructive ("output any valid").

**Root cause**: Implementation/Reasoning. The model knows the primitives (KMP, Z, greedy folding) but mis-specifies the reconstruction invariant, or handles the constructive existence check incorrectly (declares impossible when a witness exists, or emits an invalid witness).

**Key pitfalls**:

- Failing feasibility/parity checks before construction (character-count parity for palindromes).
- Greedy assignment of ambiguous positions without backtracking, producing locally-valid but globally-invalid strings.
- Prefix-function/Z edge cases at length-1 and full-length overlaps.
- Lexicographically-minimal-answer requirement ignored (any-valid produced instead of smallest).

**What to drill**: KMP/Z prefix-function occurrence counting; palindrome-partition existence + reconstruction; restore-permutation-from-k-tuples; template/question-mark completion with feasibility proof; recursive-descent parsing of small grammars.

---

## Cluster 5: Greedy + Exchange-Argument Scheduling & Binary-Search-on-Answer

**Patterns observed**: Order/select to optimize a cost (assign-to-minimize, sort-by-ratio, sliding-window removals), interleaved with "minimize the maximum / maximize the minimum" tasks solved by binary search on the answer plus a feasibility check. Includes shuttle/transport timing, coverage-with-minimum-cost, and pick-order optimizations.

**Root cause**: Reasoning. The model picks a plausible-but-unproven greedy key, or fails to recognize a monotone predicate that licenses binary search, defaulting to exponential search or a wrong sort criterion.

**Key pitfalls**:

- Sorting by the wrong comparator (absolute value vs. ratio vs. deadline); no exchange-argument check.
- Binary search bounds/precision wrong; feasibility predicate not actually monotone as assumed.
- Two-pointer/sliding-window index management off-by-one on shrink/grow.
- Tie-breaking and "cannot be done" branches unhandled.

**What to drill**: exchange-argument sort proofs; parametric "min max / max min" via binary search + greedy feasibility; sliding-window minimal-removal; interval covering with fewest increments.

---

## Cluster 6: Computational Geometry & Continuous Simulation, Emerging Residual Family

**Patterns observed**: A now-prominent block (~12% of failures) that stands out as APPS overall improved: ray reflections in mirrors/tubes, circle-intersection area, 3D bounding-box / minimal-enclosing-cylinder, rotating-motion and physics stepping, agglomeration/collision of moving bodies, polygon covering, and Euclidean-radius reachability. These are numeric, formula-heavy, tolerance-checked.

**Root cause**: Conceptual/Edge-case. Weakest area on *derivation* of the closed-form geometry and on floating-point discipline. The model either cannot set up the analytic relation (reflection unfolding, law-of-cosines segment area, projection onto an arbitrary axis) or mishandles precision and degenerate configurations.

**Key pitfalls**:

- Reflection problems not solved by coordinate unfolding; instead simulated step-by-step and diverging.
- Circle/segment area via wrong branch (containment vs. disjoint vs. partial overlap not separated).
- Floating comparisons without epsilon; answers just outside 1e-6 tolerance.
- Degeneracies: collinear points, zero-radius, tangency, division by near-zero slopes.
- Continuous-time event simulation ordered incorrectly (next-collision time not taken as a min-heap of events).

**What to drill**: reflection-by-unfolding; two-circle intersection-area case split; projection/dot-cross primitives and orientation tests; event-driven continuous simulation with a time-priority queue; epsilon-robust comparisons and degenerate-case checklists.

---

## Cluster 7: Adversarial Game Theory & Sprague-Grundy

**Patterns observed**: Two-player optimal-play outcomes: take-away/arithmetic-move games, prime-multiple and powers games, Nim-like decompositions on graphs/heaps, tournament-bribing and elimination brackets, and minimax over reachable states. Answer is a winner label, an optimal value, or a guaranteed count.

**Root cause**: Conceptual. The model does not reduce to win/lose (Grundy) states or a minimax recurrence with memoization; it substitutes heuristic or single-ply reasoning and misses parity/nimber structure.

**Key pitfalls**:

- No memoized game-state DP; recomputation blows up or gives inconsistent outcomes.
- XOR-of-Grundy-values not recognized for independent-subgame sums.
- Misidentifying terminal/losing positions and who-moves parity.
- Optimal *value* games conflated with win/lose games (needs alpha-beta / DP over values, not just a boolean).

**What to drill**: Grundy-number computation and Nim-sum over independent games; win/lose backward induction with memoization; minimax-value DP on small state spaces; parity-argument shortcuts for take-away games.

---

## Overall Assessment

The two long-standing stubborn cores remain the residual center of gravity: **counting-DP state design (Cluster 1)** and **latent-graph modeling (Cluster 2)** together account for roughly half of all failures and are the highest-leverage drill targets. The deficit is the *modeling/state-invention* step, not coding known algorithms. Failures are concentrated, not spread: the top three clusters (counting-DP, latent-graph, number-theory) dominate. The clearest **new emerging family surfacing now that APPS improved is computational geometry / continuous physical simulation (Cluster 6)**, analytic setup and floating-point/degeneracy discipline are the weakest non-core skills and were previously masked by the larger algorithmic-reasoning gaps. Prioritize state-design and graph-modeling drills first, then add a dedicated geometry-with-tolerance track.
\end{Verbatim}
\end{tcolorbox}

This example illustrates how the diagnostic artifact converts a large set of individual failures into a compact curriculum signal. Rather than treating all 337 failures uniformly, the report identifies a small number of recurring capability gaps and distinguishes their underlying causes. In particular, counting-DP state design and latent-graph modeling emerge as the two dominant weaknesses, together accounting for roughly half of the observed failures. The report further identifies computational geometry and continuous simulation as an emerging residual weakness, suggesting that the failure distribution itself evolves as previously dominant deficiencies are reduced. These diagnoses are then translated into concrete \textbf{what to drill} directions, providing Agent SDK with targeted generation objectives rather than access to the original evaluation problems.

\subsection{Generated Candidate Problems}
\label{app:generated_problems}

Following error analysis, Agent SDK converts the sanitized diagnostic reports into candidate training problems for the subsequent round. To make this diagnosis-to-generation process concrete, we show three candidate problems generated by \texttt{GPT-5.6 Sol} from the Round 03 APPS error report. The examples correspond to two dominant persistent failure clusters and one emerging residual weakness identified in the preceding analysis.

For stdin-style candidates, Agent SDK generates a set of test inputs together with a reference solution. Expected outputs are obtained automatically by executing the reference solution, rather than being manually authored by the teacher. We therefore show the generated test inputs together with each candidate below.

We additionally present special cases selected to illustrate the breadth of teacher-generated executable tests. In particular, these cases include a candidate with a comparatively large test suite spanning diverse input ranges, boundary conditions, and extreme values, complementing the smaller sets of representative inputs shown in the diagnosis-aligned examples.

\subsubsection{Example 1: Counting-DP state design}
\begin{tcolorbox}[notitlebox]
\small

\textbf{Corresponding diagnosis.}
Cluster 1 identifies a persistent state-design weakness in counting DP:
the student often fails to introduce the auxiliary state required to
capture the relevant combinatorial statistic. Permutation-statistic DP
is explicitly identified as a high-value practice direction.

\medskip

\textbf{Generated problem.}
Count the permutations of \(1,\ldots,n\) having exactly \(k\) inversions,
modulo \(10^9+7\).

\textbf{Input.}
Two integers \(n\) and \(k\), where \(n \leq 200\) and
\(k \leq 20000\).

\textbf{Output.}
The number of such permutations modulo \(10^9+7\).

\medskip

\textbf{Generated test inputs.}
\begin{lstlisting}[style=artifact]
3 1
4 0
5 10
6 7
\end{lstlisting}

\textbf{Difficulty.} Hard

\medskip

\textbf{Why this problem.}
Solving the problem requires an inversion-count state and an efficient sliding-window transition, directly exercising the state-design step highlighted in the diagnosis rather than simple implementation of a fixed recurrence.
\end{tcolorbox}

\subsubsection{Example 2: Implicit graph modeling}

\begin{tcolorbox}[notitlebox]
\small

\textbf{Corresponding diagnosis.}
Cluster 2 shows that the student frequently misses the modeling step that converts entities and relations into vertices and edges, instead attempting direct simulation or case analysis on the surface problem.

\medskip

\textbf{Generated problem.}
Consider a directed graph whose vertices are the residues
\(0,\ldots,M-1\). From every vertex \(x\), there are directed edges to
\[
    2x \bmod M
    \qquad\text{and}\qquad
    (x+1) \bmod M .
\]
Given \(M\), \(A\), and \(B\), compute the shortest distance from
\(A\) to \(B\).

\medskip
\textbf{Generated test inputs.}
\begin{lstlisting}[style=artifact]
10 3 7
1 0 0
17 0 16
\end{lstlisting}
\medskip

\textbf{Difficulty.} Medium
\medskip

\textbf{Why this problem.}
The arithmetic transition rules must first be recognized as an implicit directed graph before standard shortest-path traversal can be applied, directly targeting the missing modeling step identified in the diagnosis.
\end{tcolorbox}

\subsubsection{Example 3: Emerging geometry weakness}

\begin{tcolorbox}[notitlebox]
\small

\textbf{Corresponding diagnosis.}
Cluster 6 identifies computational geometry as an emerging residual weakness, with errors concentrated in analytic case derivation, floating-point handling, and degenerate configurations. Circle intersection is specifically highlighted as one of the problematic geometric structures.
\medskip

\textbf{Generated problem.}
Given two circles with centers \((x_1,y_1)\) and \((x_2,y_2)\) and
radii \(r_1\) and \(r_2\), compute their intersection area and print the
result to ten decimal places. Radii are nonnegative.
\medskip

\textbf{Generated test inputs.}
\begin{lstlisting}[style=artifact]
0 0 1 3 0 1
0 0 2 0 0 1
0 0 1 1 0 1
0 0 0 0 0 0
\end{lstlisting}

\medskip

\textbf{Difficulty.} Hard
\medskip

\textbf{Why this problem.}
The solution must explicitly distinguish disjoint, containment, and partial-overlap cases while handling floating-point clamping and degenerate configurations, directly targeting the geometry-specific reasoning and numerical robustness issues identified in the diagnosis.
\end{tcolorbox}

Taken together, these examples illustrate the mapping from diagnostic signals to targeted practice. Agent CLI specifies the capability gap and the failure mechanism at the category level, while Agent SDK independently instantiates that diagnosis as a new problem with a different surface form and executable specification. The resulting candidate set therefore preserves the training signal identified from student failures without exposing or paraphrasing the original evaluation instances.

\subsubsection{Example 4: BCB-style software engineering task}

The preceding examples use the \textbf{stdin} interface native to APPS. To illustrate that the authoring protocol also adapts the executable test specification to the target benchmark, we additionally show one BCB candidate generated in the \textbf{unittest} format.

\begin{tcolorbox}[notitlebox]
\small

\textbf{Corresponding diagnosis.}
In contrast to APPS-style algorithmic failures, BCB problems emphasize precise software contracts, including return types, output schemas, deterministic ordering, and explicit error behavior.
\medskip

\textbf{Generated problem.}
Given a list of item names and their corresponding revenues, return a Pandas DataFrame with columns \code{Item} and \code{Total Revenue}. Rows with the same item should be aggregated by summing their revenues, and the resulting DataFrame should be sorted by \code{Item} in ascending order. Unequal input lengths should raise a \code{ValueError}.

\medskip

\textbf{Test type.} \code{unittest}

\medskip

\textbf{Entry point.} \code{task\_func}

\medskip

\textbf{Generated test cases.}
\begin{lstlisting}[style=pythonblock]
class TestCases(unittest.TestCase):

    def test_type(self):
        self.assertIsInstance(task_func([], []), pd.DataFrame)

    def test_columns(self):
        self.assertEqual(
            list(task_func([], []).columns),
            ['Item', 'Total Revenue']
        )

    def test_values(self):
        self.assertEqual(
            task_func(
                ['b', 'a', 'b'],
                [2, 3, 4]
            ).to_dict('records'),
            [
                {'Item': 'a', 'Total Revenue': 3},
                {'Item': 'b', 'Total Revenue': 6}
            ]
        )

    def test_index(self):
        self.assertEqual(
            list(task_func(['b', 'a'], [1, 2]).index),
            [0, 1]
        )

    def test_error(self):
        with self.assertRaises(ValueError):
            task_func(['a'], [])
\end{lstlisting}

\medskip

\textbf{Difficulty.} Easy

\medskip

\textbf{Why this problem.}
Unlike the preceding \texttt{stdin}-based algorithmic candidates, this
problem is evaluated through an explicit behavioral contract. The test
suite jointly checks return type, DataFrame schema, numerical correctness,
deterministic ordering, index normalization, and error handling, reflecting
the library-oriented software-engineering skills targeted by BCB.
\end{tcolorbox}

\begingroup
\subsubsection{Example 5: Boundary-complete functional testing}

We select this candidate primarily to illustrate the breadth of the executable
tests authored together with a generated problem. Whereas the preceding
examples show only a few representative tests, this candidate includes 18 test
cases spanning small sanity checks, singleton intervals, broad ranges across
multiple digit lengths, and inputs reaching the maximum $10^{18}$ bound. It
therefore makes visible both the number of generated tests and their diversity
in input scale, interval range, and boundary coverage.

\begin{tcolorbox}[notitlebox]
\small

\textbf{Corresponding diagnosis.}
Counting-DP failures can arise from an incomplete state definition as well as
incorrect handling of leading zeros, inclusive interval endpoints, and changes
in digit length. With $R$ as large as $10^{18}$, direct enumeration is
infeasible, so the candidate requires digit DP or an equivalent combinatorial
counting method while retaining careful boundary logic.

\medskip

\textbf{Generated problem.}
Given two integers $L$ and $R$, where
$1 \leq L \leq R \leq 10^{18}$, count the integers in the inclusive
range $[L,R]$ whose decimal digits are non-decreasing from left to right.
Equal adjacent digits are allowed, and leading zeros are not considered part
of a number.

\medskip

\textbf{Test type.} \code{functional}

\medskip

\textbf{Entry point.} \code{count\_nondecreasing}

\medskip

\textbf{Generated test inputs.}
\begin{lstlisting}[style=artifact]
[1, 10]
[1, 22]
[10, 99]
[1, 1000]
[500, 500]
[1, 1000000000000000000]
[123456, 987654321]
[100000000000000000, 1000000000000000000]
[1, 1]
[10, 10]
[11, 11]
[12, 12]
[21, 22]
[19, 21]
[99, 100]
[999, 1000]
[120, 122]
[1000000000000000000, 1000000000000000000]
\end{lstlisting}

\medskip

\textbf{Difficulty.} Hard

\medskip

\textbf{Why this problem.}
The 18 generated tests exercise more than aggregate correctness on ordinary
ranges. They include valid and invalid singleton intervals, ranges whose
endpoints differ in validity, repeated digits, transitions such as
$99 \rightarrow 100$ and $999 \rightarrow 1000$, broad intervals spanning
multiple digit lengths, and the maximum $10^{18}$ boundary. This coverage
tests the conversion from prefix counts to an inclusive range,
$\operatorname{cnt}(R)-\operatorname{cnt}(L-1)$, together with the started
state used to exclude leading zeros. The case illustrates that teacher-generated
problems can pair a targeted algorithmic skill with an executable suite that
checks the boundary behavior required for a correct implementation.
\end{tcolorbox}
\endgroup

\subsection{Verification of Generated Problems}
\label{app:question_verification}

The candidate problems described above are not inserted directly into the next training round. Instead, every candidate undergoes a mandatory self-verification stage that checks whether its reference solution, generated tests, and executable grading specification are mutually consistent. Importantly, verification invokes the same grader implementation used during training, so candidates are tested under the same evaluation interface that will later determine their training reward. The purpose of this stage is therefore to filter out candidates that are non-executable, internally inconsistent, or incompatible with the downstream grader.

\paragraph{Self-verification procedure.}
Each generated candidate contains a problem statement, a reference solution, a test type, and the corresponding test source. Verification proceeds in \textbf{two main stages}. First, the verifier constructs an executable test specification from the authored tests and the reference solution. For test types requiring explicit expected outputs, these outputs are grounded by actually executing the reference solution rather than being independently authored by the
teacher. Second, the resulting specification is passed together with the reference solution to the training grader. A candidate is retained only when the reference solution receives a score of exactly $1.0$. Any failed test, execution error, timeout, or malformed specification causes the candidate to be rejected.

\begin{figure*}[t]
\centering
\begin{tikzpicture}[
    box/.style={
        draw=black!35,
        rounded corners=2pt,
        align=center,
        font=\scriptsize,
        inner sep=5pt,
        fill=gray!3,
        text width=4.4cm
    },
    test/.style={
        draw=black!30,
        rounded corners=2pt,
        align=center,
        font=\scriptsize,
        inner sep=4pt,
        fill=orange!4,
        text width=3.2cm
    },
    decision/.style={
        diamond,
        draw=black!35,
        align=center,
        font=\scriptsize,
        inner sep=1.5pt,
        aspect=2.1,
        fill=gray!3
    },
    arrow/.style={
        -{Latex[length=1.5mm]},
        thin,
        draw=black!60
    }
]

\node[box, text width=6.0cm] (candidate) {
    \textbf{Generated Candidate}\\[1mm]
    problem + reference solution + \code{test\_type}
    + authored test source
};

\node[box, below=7mm of candidate, text width=5.4cm] (dispatch) {
    \textbf{Construct Executable Test Specification}\\[1mm]
    dispatch according to \code{test\_type}
};

\node[test, below=10mm of dispatch, xshift=-5.4cm] (stdin) {
    \textbf{\texttt{stdin}}\\[1mm]
    Run the reference program on each generated input\\
    $\downarrow$\\
    Capture stdout as the expected output
};

\node[test, below=10mm of dispatch, xshift=-1.8cm] (functional) {
    \textbf{\texttt{functional}}\\[1mm]
    Call the reference function on each argument list\\
    $\downarrow$\\
    Record the returned values
};

\node[test, below=10mm of dispatch, xshift=1.8cm] (assert) {
    \textbf{\texttt{assert}}\\[1mm]
    Evaluate each authored function call using the reference solution\\
    $\downarrow$\\
    Construct explicit assertions
};

\node[test, below=10mm of dispatch, xshift=5.4cm] (unittest) {
    \textbf{\texttt{unittest}}\\[1mm]
    Execute the authored \texttt{TestCase}
    directly against the reference solution\\
    $\downarrow$\\
    Use the BCB runtime environment
};

\node[box, below=48mm of dispatch, text width=5.6cm] (spec) {
    \textbf{Final Grounded} \code{test\_json}\\[1mm]
    serialize and deserialize through JSON so the verified
    representation matches the stored training representation
};

\node[box, below=7mm of spec, text width=5.6cm] (grader) {
    \textbf{Same Grader Used in Training}\\[1mm]
    \texttt{verify(reference, test\_type, test\_json)}
};

\node[decision, below=8mm of grader] (score) {
    score $=1.0$?
};

\node[box, below left=8mm and 12mm of score, text width=2.7cm] (accept) {
    \textbf{Accept}\\
    candidate is retained
};

\node[box, below right=8mm and 12mm of score, text width=3.9cm] (reject) {
    \textbf{Reject}\\
    failed test, execution error,
    timeout, or invalid specification
};

\draw[arrow] (candidate) -- (dispatch);

\coordinate (split) at ([yshift=-6mm]dispatch.south);

\draw[-] (dispatch.south) -- (split);

\draw[-]
    (stdin.north |- split)
    --
    (unittest.north |- split);

\draw[-]
    (split)
    --
    (split -| functional.north);

\draw[arrow]
    (stdin.north |- split)
    --
    (stdin.north);

\draw[arrow]
    (functional.north |- split)
    --
    (functional.north);

\draw[arrow]
    (assert.north |- split)
    --
    (assert.north);

\draw[arrow]
    (unittest.north |- split)
    --
    (unittest.north);

\coordinate (merge) at ([yshift=7mm]spec.north);

\draw[-]
    (stdin.south)
    --
    (stdin.south |- merge);

\draw[-]
    (functional.south)
    --
    (functional.south |- merge);

\draw[-]
    (assert.south)
    --
    (assert.south |- merge);

\draw[-]
    (unittest.south)
    --
    (unittest.south |- merge);

\draw[-]
    (stdin.south |- merge)
    --
    (unittest.south |- merge);

\draw[arrow]
    (merge)
    --
    (spec.north);

\draw[arrow] (spec) -- (grader);
\draw[arrow] (grader) -- (score);

\draw[arrow]
    (score)
    --
    node[left, font=\scriptsize] {Yes}
    (accept);

\draw[arrow]
    (score)
    --
    node[right, font=\scriptsize] {No}
    (reject);

\end{tikzpicture}

\caption{Self-verification of generated candidate problems.}
\label{fig:candidate_self_verification}
\end{figure*}
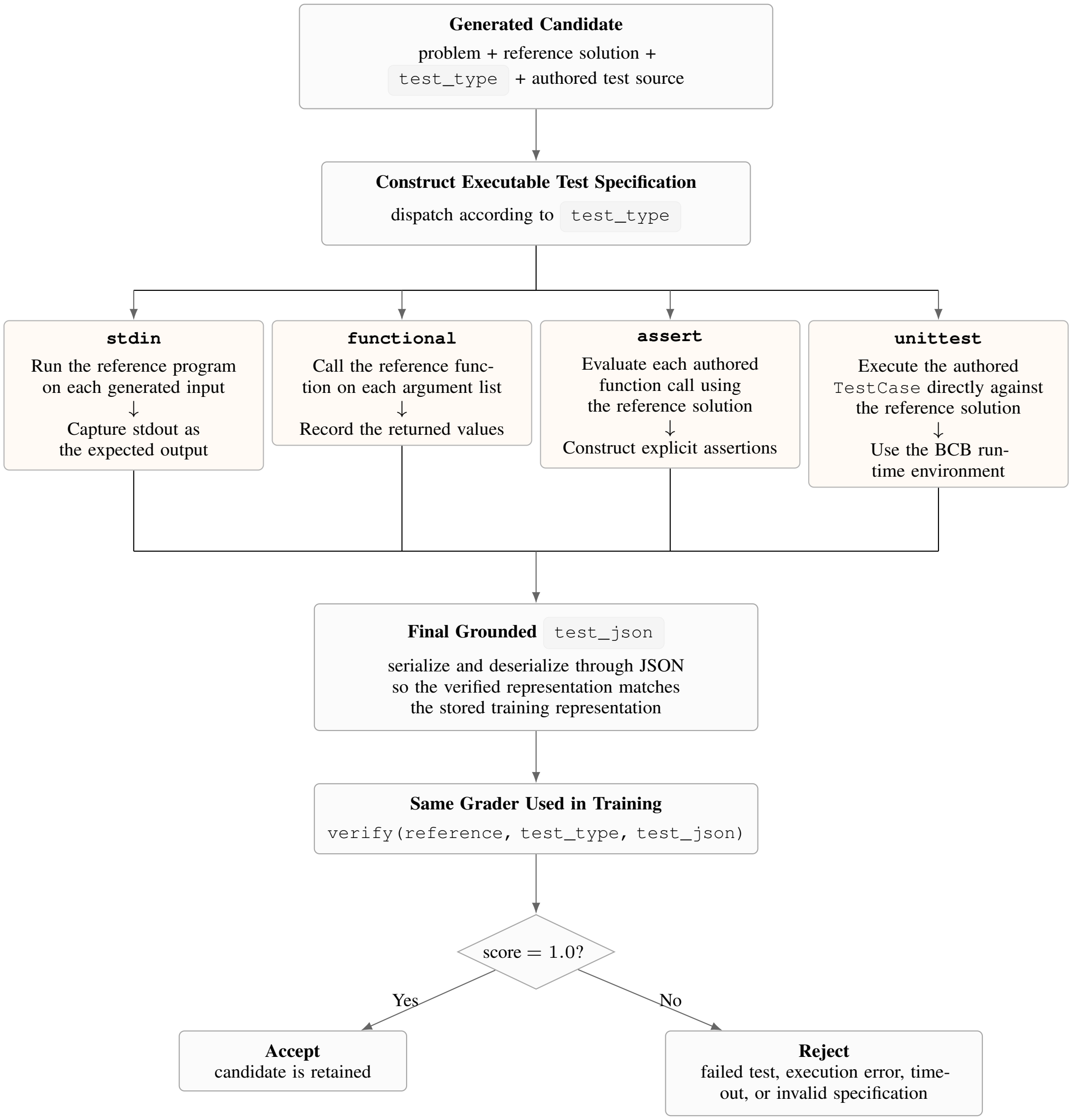

\paragraph{Test grounding across evaluation interfaces.}
Figure~\ref{fig:candidate_self_verification} shows that the grounding procedure depends on the evaluation interface. For \texttt{stdin} problems, each generated input string is executed against the reference program and its stdout becomes the expected output. For \texttt{functional} problems, the reference function is invoked on each generated argument list and its return value is recorded as ground truth. For \texttt{assert} problems, the authored function calls are evaluated under the reference implementation and converted into explicit assertions. For \texttt{unittest} problems, the test suite already specifies the expected behavior, so the complete \texttt{unittest.TestCase} is executed directly against the reference implementation without a separate output-grounding step. If a fully constructed \code{test\_json} is already provided, the verifier uses that specification directly rather than reconstructing it from the convenience fields.

For BCB-style \texttt{unittest} candidates, verification is additionally performed with the same dedicated Python environment used by BCB training and evaluation. This is important for library-dependent tasks involving packages such as Pandas, Matplotlib, NumPy, or SciPy, whose behavior may depend on the execution environment.

\paragraph{Consistency with downstream grading.}
After grounding, the complete test specification is serialized and deserialized through JSON before it is graded. Consequently, the object passed to the verifier has the same serialized structure as the \code{test\_json} subsequently stored and consumed by the training pipeline. Non-serializable reference outputs are rejected at this stage, preventing candidates from passing verification under an in-memory representation that cannot later be reproduced during training.

The grounded specification and reference solution are then evaluated by the same \texttt{grade} function used by the training grader. Verification therefore checks the complete executable path from the generated tests, through their stored representation, to the downstream grading interface,
rather than relying on a separate lightweight checker.

\paragraph{Acceptance and post-processing.}
Only candidates whose reference solution obtains a perfect grader score of $1.0$ are retained. Exceptions raised during grounding or execution, timeouts, malformed test specifications, and any score below $1.0$ result in rejection. After this verification step, the surviving candidates are de-duplicated by their normalized problem statements to remove repeated generations across authoring batches. The remaining problems, together with their grounded \code{test\_json}, reference solutions, difficulty labels, and generation rationales, form the verified problem set used by the subsequent training round.

\subsection{Fine-Grained Characterization of Generated Task Pools}
\label{app:generated_pool_analysis}


Using \texttt{GPT-5.6 Sol} as the teacher, we provide a fine-grained characterization of the verified targeted and untargeted task pools along four complementary dimensions: \textit{error alignment}, which measures how well generated tasks cover and match the student's diagnosed failure clusters; \textit{category diversity}, which assesses the breadth and balance of the represented algorithmic categories; \textit{task difficulty and test coverage}, which examine the difficulty distribution together with the number and scale of executable tests; and \textit{within-category similarity}, which quantifies whether tasks within the same category are overly repetitive. These analyses examine whether targeted generation remains aligned with the student's weaknesses without narrowing the task distribution or producing redundant practice.

\subsubsection{Error alignment.}

\textit{Targeted Generation} conditions task generation on a detailed diagnostic report of the student's failure types and error clusters. This report provides explicit guidance about which recurring weaknesses the generated exercises should address. In contrast, \textit{Untargeted Generation} has access to neither the report nor the failed problems and therefore generates tasks without information about the student's specific errors. To assess error alignment under a common reference, we use the 116 clusters diagnosed in the targeted setting as a post-hoc taxonomy for both 1,000-task pools. We examine both how broadly each pool covers the identified weaknesses and how much of its generated practice corresponds to those weaknesses.

\textit{Targeted Generation} covers 105 of the 116 diagnosed clusters (90.52\%), compared with 80 (68.97\%) for \textit{Untargeted Generation}. This difference is expected to some extent because the reference clusters originate from the diagnostic report available only to targeted generation. Cluster coverage alone, however, does not indicate whether most generated tasks address those weaknesses: a pool can cover many clusters while devoting only a small share of its tasks to them. The task-level results show that 937 of the 1,000 targeted tasks (93.70\%) match diagnosed clusters, compared with 655 (65.50\%) untargeted tasks. Thus, the advantage appears in both the breadth of weakness coverage and the proportion of relevant practice. Together, these results suggest that diagnostic conditioning helps distribute generated exercises across a wider range of identified weaknesses while keeping more of the training material focused on the student's unresolved errors.

\subsubsection{Category diversity.}
To examine whether conditioning on diagnosed errors produces an overly narrow task distribution, we group the 116 error clusters into 21 broader algorithmic categories, including dynamic programming, graph and tree algorithms, and greedy algorithms, and classify the generated tasks according to this taxonomy. We quantify category diversity using the effective number of categories, $D_{\mathrm{eff}}=\exp(H)$, where $H=-\sum_{i=1}^{21}p_i\ln p_i$ and $p_i$ is the proportion of generated tasks assigned to category $i$. Unlike the raw number of represented categories, $D_{\mathrm{eff}}$ also accounts for distributional balance: it is largest when tasks are distributed evenly across categories and decreases as the pool becomes concentrated in a few categories.

\begin{table*}[!t]
\begingroup
\centering
\caption{Category diversity of targeted and untargeted generation across the five adaptive rounds.}
\label{tab:generated_category_diversity}
\setlength{\tabcolsep}{7pt}
\renewcommand{\arraystretch}{1.08}
\makebox[\textwidth][c]{%
\begin{minipage}{0.6\textwidth}
\centering
\resizebox{\linewidth}{!}{%
\begin{tabular}{llrrrl}
\toprule
\textbf{Generation} & \textbf{Round} & \textbf{$n$} & \textbf{Categories} & \textbf{$D_{\mathrm{eff}}$} & \textbf{Largest category (share)} \\
\midrule
\multirow{6}{*}{Targeted}
& 1   & 200  & 21 & 17.8 & Greedy/Tree (10\%) \\
& 2   & 200  & 20 & 16.6 & Pandas operations (12\%) \\
& 3   & 200  & 18 & 16.2 & Bitwise/XOR (14\%) \\
& 4   & 200  & 20 & 16.6 & NumPy/SciPy operations (12\%) \\
& 5   & 200  & 21 & 17.9 & Greedy/Tree (11\%) \\
& \textbf{All} & \textbf{1,000} & \textbf{21} & \textbf{18.5} & \textbf{Greedy/Tree (10.5\%)} \\
\midrule
\multirow{6}{*}{Untargeted}
& 1   & 200  & 17 & 12.3 & NumPy/SciPy operations (9\%) \\
& 2   & 200  & 19 & 13.7 & Greedy (16\%) \\
& 3   & 200  & 17 & 10.6 & Pandas operations (29\%) \\
& 4   & 200  & 17 & 13.6 & Range-query data structures (17\%) \\
& 5   & 200  & 13 & 9.3  & Plotting (31\%) \\
& \textbf{All} & \textbf{1,000} & \textbf{21} & \textbf{17.1} & \textbf{Pandas operations (13.6\%)} \\
\bottomrule
\end{tabular}%
}
\end{minipage}%
}
\endgroup
\end{table*}

As shown in Table~\ref{tab:generated_category_diversity}, \textit{Targeted Generation} consistently achieves higher effective diversity $D_{\mathrm{eff}}=\exp(H)$, than \textit{Untargeted Generation} across all five adaptive rounds. When aggregating generated tasks, its effective diversity reaches 18.5, compared with 17.1 for untargeted generation, despite both covering all 21 categories. This advantage reflects not only broad category coverage but also a more balanced distribution of generated tasks. In particular, the largest category accounts for only 10.5\% of targeted tasks, compared with 13.6\% of untargeted tasks. These findings indicate that error-targeted generation maintains both topic diversity and balanced coverage, rather than concentrating on a limited set of error-related categories.

\subsubsection{Task difficulty and test coverage.}
To avoid teacher self-assessment, we use \texttt{DeepSeek-R1}~\citep{guo2025deepseek} to independently label both pools by difficulty. Of the 1,000 targeted tasks, 59.3\% are easy, 37.6\% medium, and 3.1\% hard; the corresponding untargeted proportions are 72.4\%, 27.4\%, and 0.2\%. Medium- or hard-difficulty tasks thus constitute 40.7\% of \textit{Targeted Generation} versus 27.6\% of \textit{Untargeted Generation}, showing that error conditioning shifts the pool toward more challenging problems.

We further examine the executable tests accompanying each algorithmic task. \textit{Untargeted Generation} provides 3.5 test cases per task on average and at most five tests for any task. \textit{Targeted Generation} provides 7.9 test cases per task on average, and 2.2\% of its test inputs reach stress-test scale. For context, APPS and LiveCodeBench contain an average of 7.8 and 11.7 test cases per task, respectively. The targeted pool therefore approaches code benchmarks in average test count and additionally contains large-scale inputs, providing broader coverage of boundary and stress conditions than the untargeted pool.

\subsubsection{Within-category similarity.}
Category-level coverage alone does not reveal whether tasks within a category are near-duplicates. Using the 21 categories defined above, we mask numerical values in each problem statement and represent the resulting text as a TF--IDF vector. For tasks $x_i$ and $x_j$, we compute cosine similarity as $s(x_i,x_j)=\mathbf{v}_i^\top\mathbf{v}_j/(\lVert\mathbf{v}_i\rVert\lVert\mathbf{v}_j\rVert)$ and average it over all within-category pairs: $S_c=\frac{2}{n_c(n_c-1)}\sum_{i<j}s(x_i,x_j)$, where $n_c$ is the number of tasks in category $c$. We compare \textit{Targeted Generation} and \textit{Untargeted Generation} with \textit{Benchmark Failures}, comprising problems that the student fails on the original benchmarks. Lower similarity indicates less lexical repetition.

\begin{table}[htbp]
\begingroup
\centering
\caption{Within-category lexical similarity of generated tasks and benchmark failures.}
\label{tab:generated_within_category_similarity}
\setlength{\tabcolsep}{5pt}
\renewcommand{\arraystretch}{0.94}
\scriptsize
\makebox[\textwidth][c]{%
\begin{minipage}{0.62\textwidth}
\centering
\begin{tabular*}{\linewidth}{@{\extracolsep{\fill}}llll@{}}
\toprule
\textbf{Category} & \textbf{Targeted} & \textbf{Untargeted} & \textbf{Benchmark failures} \\
\midrule
Counting/comb. mod $p$    & 0.123 (85) & 0.141 (76)  & 0.138 (119) \\
Optimization DP           & 0.083 (35) & 0.117 (45)  & 0.107 (136) \\
Digit DP                  & 0.237 (38) & 0.337 (7)   & 0.134 (13) \\
Graph \& Tree             & 0.103 (105) & 0.131 (82)  & 0.121 (147) \\
Greedy/Binary Search      & 0.074 (81) & 0.100 (76)  & 0.111 (206) \\
Range-query DS            & 0.097 (41) & 0.126 (67)  & 0.150 (84) \\
Number Theory             & 0.110 (45) & 0.140 (60)  & 0.121 (101) \\
Bitwise/XOR               & 0.123 (38) & 0.154 (36)  & 0.157 (32) \\
Strings                   & 0.078 (19) & 0.180 (24)  & 0.118 (107) \\
Geometry/Float            & 0.103 (36) & 0.135 (23)  & 0.091 (55) \\
Game Theory               & 0.184 (35) & 0.456 (19)  & 0.172 (24) \\
Constructive/Ad-hoc       & 0.077 (26) & 0.117 (63)  & 0.092 (218) \\
Matplotlib/Seaborn        & 0.140 (56) & 0.181 (62)  & 0.078 (276) \\
Pandas Operations         & 0.122 (83) & 0.147 (136) & 0.081 (168) \\
Scikit-learn              & 0.115 (28) & 0.310 (7)   & 0.084 (55) \\
NumPy/SciPy/Stats         & 0.127 (69) & 0.106 (56)  & 0.077 (59) \\
File/OS/Subprocess        & 0.121 (39) & 0.130 (45)  & 0.105 (85) \\
Regex/Text/Collections    & 0.078 (47) & 0.124 (54)  & 0.084 (47) \\
Datetime/Timezone         & 0.149 (37) & 0.249 (15)  & 0.065 (41) \\
Serialization/Hash/HTTP   & 0.125 (52) & 0.131 (34)  & 0.073 (109) \\
Pure-Python Contract      & 0.153 (5)  & 0.156 (13)  & --- \\
\midrule
\textbf{Weighted mean}    & \textbf{0.118} & \textbf{0.145} & \textbf{0.102} \\
\bottomrule
\end{tabular*}
\end{minipage}%
}
\endgroup
\end{table}

Table~\ref{tab:generated_within_category_similarity} reports mean pairwise cosine similarity within each algorithmic category, with the number of tasks $n$ shown in parentheses. Lower values indicate less lexical repetition, and the weighted mean aggregates category-level similarities using their corresponding category sizes. Comparing tasks within the same category helps distinguish variation among related problems from diversity arising simply from covering different topics. \textit{Targeted Generation} exhibits lower similarity than \textit{Untargeted Generation} in 20 of the 21 categories, indicating that this pattern extends across most of the task taxonomy. Its category-size-weighted mean is also lower and closer to that of \textit{Benchmark Failures}. These results suggest that conditioning on diagnosed weaknesses does not require repeatedly generating similarly worded problem statements. Instead, exercises targeting related weaknesses can retain lexical variation within the same algorithmic category. Combined with the preceding error-alignment results, this finding suggests that targeted generation can keep practice relevant to the student's diagnosed errors without narrowing it to a repetitive set of problem formulations.

\section{Representative Cases on OOD Test Benchmarks}

We examine representative examples from the out-of-distribution test benchmarks to characterize both the capabilities acquired by the trained student and its remaining limitations. For each benchmark, we summarize the task format, evaluation protocol, and aggregate performance, then analyze one or two diagnostically informative cases, including both representative failures and, when appropriate, successfully solved challenging problems. These cases highlight transferable capabilities as well as recurring weaknesses in reasoning, implementation, and self-verification.

\subsection{CodeContests}
CodeContests~\citep{li2022competition} evaluates competitive-programming ability through problems that require algorithm design, complexity-aware reasoning, and executable implementation. Each instance provides a \textbf{natural-language problem statement} together with a standard \code{input/output} specification and a set of executable tests. The model is required to generate a complete program that reads from standard input and writes the required answer to standard output. A problem is counted as solved only when the generated program passes the associated execution tests.

Table~\ref{tab:codecontest_difficulty} further breaks down the performance of the three \textsc{CASE} students by Codeforces problem index and problem rating. Across all three teachers, performance generally decreases as problem difficulty increases, with substantially higher Pass@1 on lower-rated problems and considerably lower accuracy in the highest-rating group. The rating-based breakdown exhibits a clearer monotonic trend than the contest-specific problem index, whose higher-index categories contain relatively few instances and are not globally calibrated across contests. Despite differences in absolute performance, the three teacher configurations show broadly similar difficulty-dependent behavior, suggesting that the remaining errors are concentrated on more demanding competitive-programming problems.

\begin{table*}[!t]
    \centering
    \small
    \caption{CodeContests performance across Codeforces problem indices and rating ranges.}
    \label{tab:codecontest_difficulty}
    \begin{threeparttable}
    \setlength{\tabcolsep}{4pt}
    \renewcommand{\arraystretch}{1.05}

    \resizebox{0.75\textwidth}{!}{%
    \begin{tabular}{llc|cc|cc|cc}
    \toprule
    \multirow{2}{*}{\raisebox{-0.45ex}{\textbf{Grouping}}}
    & \multirow{2}{*}{\raisebox{-0.45ex}{\textbf{Range}}}
    & \multirow{2}{*}{\raisebox{-0.45ex}{\textbf{\# Tasks}}}
    & \multicolumn{2}{c}{\textbf{\textsc{CASE}} with Claude Opus-5}
    & \multicolumn{2}{c}{\textbf{\textsc{CASE}} with GPT-5.6 Sol}
    & \multicolumn{2}{c}{\textbf{\textsc{CASE}} with Kimi-K3} \\
    
    \cmidrule(lr){4-5}
    \cmidrule(lr){6-7}
    \cmidrule(lr){8-9}
    &&&  \# Solved & Pass@1 & \# Solved & Pass@1 & \# Solved & Pass@1 \\
    \midrule

    \multirow{8}{*}{\makecell[l]{CF Index\textsuperscript{$\dagger$}}}
    & A  & 39 & 32 & 82.05 & 34 & \best{87.18} & 33 & 84.62 \\
    & B  & 41 & 27 & 65.85 & 27 & 65.85 & 27 & 65.85 \\
    & C  & 42 & 21 & 50.00 & 22 & \best{52.38} & 21 & 50.00 \\
    & D  & 45 & 15 & 33.33 & 12 & 26.67 & 16 & \best{35.56} \\
    & E  & 41 & 13 & 31.71 & 11 & 26.83 & 15 & \best{36.59} \\
    & F  & 34 & 5  & 14.71 & 6 & \best{17.65} & 5 & 14.71 \\
    & G  & 16 & 4  & 25.00 & 4  & 25.00 & 5 & \best{31.25} \\
    & H+ & 18 & 6  & 33.33 & 10 & \best{55.56} & 8 & 44.44 \\
    
    \midrule
    \multirow{5}{*}{\makecell[l]{CF Rating\textsuperscript{$\ddagger$}}}
    & $\leq 1200$ & 76 & 61 & \best{80.26} & 60 & 78.95 & 60 & 78.95 \\
    & $1200 \sim 1600$ & 38 & 22 & 57.89 & 22 & 57.89 & 24 & \best{63.16} \\
    & $1601 \sim 2000$ & 47 & 19 & \best{40.43} & 18 & 38.30 & 19 & \best{40.43} \\
    & $2001 \sim 2400$ & 47 & 12 & 25.53 & 17 & \best{36.17} & 14 & 29.79 \\
    & $\geq 2400$ & 68 & 9  & 13.24 & 9 & 13.24 & 13 & \best{19.12} \\
    
    \midrule
    \multicolumn{2}{c}{\textbf{Total}} & 276 & 123 & 44.57 & 126 & 45.65 & \textbf{130} & \textbf{47.10} \\

    \bottomrule
    \end{tabular}
    }
    \vspace{2pt}

    {\scriptsize
    \raggedright
    For each teacher, we report one randomly selected run from the repeated
    training experiments. Shaded cells indicate the best Pass@1 within each difficulty group; ties are all highlighted.

    \smallskip
    \textsuperscript{$\dagger$}\textbf{CF Index} denotes the Codeforces
    problem index (\texttt{cf\_index}) within the original contest
    (A, B, C, \ldots). Later indices generally correspond to harder
    problems, but the scale is contest-specific and is not globally
    calibrated. \textbf{H+} aggregates all problems with index H or later
    because these categories contain only a small number of instances.

    \smallskip
    \textsuperscript{$\ddagger$}\textbf{CF Rating} denotes the Codeforces
    problem rating (\texttt{cf\_rating}), a numerical estimate of problem
    difficulty that is more comparable across contests. Larger values indicate more difficult problems.
    \par
    }
    \end{threeparttable}
\end{table*}

The following case is drawn from the student trained with \textsc{CASE} using \texttt{GPT-5.6 Sol} as the teacher. We select \textit{Arena} as a representative failure because the model develops several correct local observations but fails to derive the general combinatorial structure. Instead, it replaces the unresolved derivation with a closed-form expression inferred from the provided examples, revealing a failure of generalization and self-verification.

\textbf{Case 1: Arena}

\begin{tcolorbox}[notitlebox]

\textbf{Problem.} There are $n$ heroes fighting in the arena. Initially, the $i$-th hero
has $a_i$ health points.

The fight in the arena takes place in several rounds. At the beginning of each round, each alive hero deals $1$ damage to all other heroes. Hits of all heroes occur simultaneously. Heroes whose health is less than $1$ at the end of the round are considered killed.

If exactly $1$ hero remains alive after a certain round, then he is declared the winner. Otherwise, there is no winner.

Your task is to calculate the number of ways to choose the initial
health points for each hero $a_i$, where $1 \leq a_i \leq x$, so that
there is no winner of the fight. The number of ways can be very large,
so print it modulo $998244353$. Two ways are considered different if
at least one hero has a different amount of health. For example,
$[1,2,1]$ and $[2,1,1]$ are different.

\textbf{Input.} The only line contains two integers $n$ and $x$ ($2 \leq n \leq 500$; $1 \leq x \leq 500$).

\textbf{Output.} Print one integer. The number of ways to choose the initial health
points for each hero $a_i$, where $1 \leq a_i \leq x$, so that there
is no winner of the fight, taken modulo $998244353$.

\medskip

\textbf{Student response (selected excerpt).}

The model first reasons correctly about several special cases. In
particular, it observes that when $n>x$, every hero dies in the first
round, and verifies the first three public examples individually.
However, after repeatedly failing to derive a general counting rule, it
begins to infer a pattern directly from these examples:

\begin{quote}
\small
\begin{lstlisting}[style=artifact]
From the examples:
- n=2, x=5: 5 = x
- n=3, x=3: 15 = 3 * 5
- n=5, x=4: 1024 = 4^5

...

For n <= x: x * (x+2)^(n-2)
For n > x: x^n
\end{lstlisting}
\end{quote}

It then implements the guessed rule as

\begin{quote}
\small
\begin{lstlisting}[style=pythonblock]
if n > x:
    ans = pow(x, n, MOD)
else:
    ans = (x * pow(x + 2, n - 2, MOD)) % MOD
\end{lstlisting}
\end{quote}

Finally, the response claims that the same formula reproduces the
public case $n=13,x=37$:

\begin{quote}
\small
\begin{lstlisting}[style=artifact]
# n=13, x=37: 976890680
# (n <= x, formula: 37 * 39^11 mod 998244353)
\end{lstlisting}
\end{quote}

\medskip

\textbf{Ground truth.}

The correct answer for $n=13$ and $x=37$ is 976890680. Therefore, the proposed closed-form expression does not describe the general elimination process.

\medskip

{\setlength{\fboxsep}{0pt}\noindent\colorbox{gray!10}{\parbox{\dimexpr\linewidth-2\fboxsep}{\bfseries Failure analysis.}}}

The model makes several correct local observations about the dynamics, including the damage received by each surviving hero and the special case in which all heroes are eliminated in the first round. However, it does not derive the combinatorial structure required to count the general case. Instead, after repeatedly noting that it lacks a general formula, it fits the expression $x(x+2)^{n-2}$ to a small number of sample cases and adopts it without a proof or independent validation. Crucially, the response states that the formula matches the examples without actually checking the final sample, for which its own formula gives a different result. The failure therefore arises from replacing an unresolved counting problem with an unsupported pattern inferred from insufficient evidence.

\medskip

{\setlength{\fboxsep}{0pt}\noindent\colorbox{gray!10}{\parbox{\dimexpr\linewidth-2\fboxsep}{\bfseries Failure type.}}}

\smallskip
\noindent
Unsupported generalization from examples and insufficient self-verification.
\end{tcolorbox}

\subsection{MATH500}

MATH-500~\citep{lightman2024let} is a 500-problem subset of the test set of the MATH benchmark~\citep{hendrycks2021measuring}, covering competition-style mathematics across topics such as algebra, geometry, number theory, and counting and probability. Each instance consists of a natural-language mathematical problem together with a reference solution and final answer. The model is prompted to generate a complete reasoning process and provide its final answer in a designated \texttt{\textbackslash boxed\{\}} format. For evaluation, we extract the final boxed answer, normalize equivalent formatting such as whitespace, LaTeX notation, and numerical representations, and compare it against the reference answer.

We select two representative cases for closer inspection. The correct one illustrates successful transfer of structured mathematical reasoning, the wrong one reveals a remaining failure mode in which an initially correct formulation is overturned by subsequent misinterpretation.

\textbf{Case 1: Distances to Three Orthogonal Planes}

\begin{tcolorbox}[notitlebox]

\textbf{Problem.} For a point $P,$ let $d_1,$ $d_2$ and $d_3$ represents the distances from $P$ to the planes $x-z=0,$ $x-2y+z=0,$ and $x+y+z=0.$ Let $S$ be the set of points $P$ such that
\[
d_1^2+d_2^2+d_3^2=36.
\]
Find the region of the volume enclosed by $S.$

\medskip

\textbf{Student response.}

The model first writes the distances to the three planes as
\[
d_1=\frac{|x-z|}{\sqrt{2}},\qquad
d_2=\frac{|x-2y+z|}{\sqrt{6}},\qquad
d_3=\frac{|x+y+z|}{\sqrt{3}}.
\]
It then observes that the corresponding unit normal vectors are mutually orthogonal. Consequently, the squared distances are exactly the squared projections of $(x,y,z)$ onto an orthonormal basis, giving
\begin{quote}
\small
\[
d_1^2+d_2^2+d_3^2
=
x^2+y^2+z^2.
\]
\[
x^2+y^2+z^2=36.
\]
\end{quote}

The model therefore identifies $S$ as a sphere of radius $6$ and
computes the enclosed volume as
\[
V=\frac{4}{3}\pi(6)^3=288\pi.
\]

\medskip

\textbf{Ground truth.}
$\boxed{288\pi}$

\medskip

{\setlength{\fboxsep}{0pt}\noindent\colorbox{gray!10}{\parbox{\dimexpr\linewidth-2\fboxsep}{\bfseries Capability analysis.}}}

The model does more than directly expand the three distance formulas. It recognizes that the normalized plane normals form an orthonormal basis and interprets the distances as orthogonal projections. This reduces an apparently complicated quadratic constraint to the standard sphere equation $x^2+y^2+z^2=36$. The reasoning correctly connects analytic geometry, vector orthogonality, and the geometric interpretation of the resulting quadratic form.

\medskip

{\setlength{\fboxsep}{0pt}\noindent\colorbox{gray!10}{\parbox{\dimexpr\linewidth-2\fboxsep}{\bfseries Capability demonstrated.}}}

\smallskip
\noindent
Structural geometric reasoning and cross-representation abstraction.

\end{tcolorbox}

\textbf{Case 2: Cars in Three Lanes}

\begin{tcolorbox}[notitlebox]

\textbf{Problem.} Six cars pull up to a red light, one at a time. At the light, there are three lanes, one left-turn lane, one straight-going lane, and one right-turn lane. How many ways can the cars stack up so that all three lanes are occupied?

Note that if the first car turns left and the second goes straight, this is considered different from the first car going straight and the second car turning left. In other words, the cars are distinguishable, but pull up to the intersection in a fixed order.

\medskip

\textbf{Student response.}

The model initially interprets the problem correctly as assigning each of the six cars to one of three lanes while requiring every lane to be used. It applies inclusion--exclusion and obtains

\begin{quote}
\small
\[
3^6
-
3\cdot 2^6
+
3\cdot 1^6
=
729-192+3
=
540.
\]
\end{quote}

However, it subsequently reinterprets the problem as allowing the cars
to be independently reordered within each lane. Under this alternative
interpretation, it arranges all six cars and inserts two dividers:

\begin{quote}
\small
\[
6!\binom{5}{2}
=
720\times 10
=
7200.
\]
\end{quote}

The model ultimately discards its earlier result and outputs
\textbf{7200}.

\medskip

\textbf{Ground truth.}
The correct answer is $\boxed{540}$. Because the cars arrive in a fixed order, once each car is assigned to a lane, its relative position within that lane is already determined. Hence no additional permutation of cars within lanes should be counted. The valid assignments are exactly the surjections from six distinguishable cars to three distinct lanes:
\[
3^6-3\cdot2^6+3=540.
\]

\medskip

{\setlength{\fboxsep}{0pt}\noindent\colorbox{gray!10}{\parbox{\dimexpr\linewidth-2\fboxsep}{\bfseries Failure analysis.}}}

The model reaches the correct combinatorial formulation and explicitly derives the correct value $540$, but then overrides it after introducing an additional ordering degree of freedom that is excluded by the problem statement. In particular, the fixed arrival order already determines the relative order of cars sharing a lane, so multiplying by within-lane permutations double-counts configurations. This case is therefore notable not for an inability to derive the correct solution, but for failing to preserve an already correct interpretation when reconsidering the problem.

\medskip

{\setlength{\fboxsep}{0pt}\noindent\colorbox{gray!10}{\parbox{\dimexpr\linewidth-2\fboxsep}{\bfseries Failure type.}}}

\smallskip
\noindent
Constraint misinterpretation and combinatorial overcounting.

\end{tcolorbox}

\subsection{FinReasoning}

FinanceReasoning~\citep{tang2025financereasoning} evaluates financial numerical reasoning across a broad range of financial concepts and formulas. It extends and refines questions from four existing financial datasets, including 908 newly annotated problems with detailed Python solutions and stricter evaluation criteria. Its more challenging problems require models to select and compose multiple financial formulas while maintaining numerical precision across intermediate calculations. In our evaluation, we adopt the \textbf{program-of-Thought} setting, where the model generates a self-contained Python program from the provided context and question, and the executed result is compared with the reference answer. This setting evaluates both the formulation of the required financial computation and its executable realization.

\textbf{Case 1: Portfolio Variance with Covariance}

\begin{tcolorbox}[notitlebox]

\textbf{Problem.} An investor is considering forming a portfolio consisting of two stocks, Stock A and Stock B. The investor aims to find the variance of this new
portfolio to understand its risk level. Stock A has an expected variance
of 0.04, while Stock B has an expected variance of 0.09. The covariance
between Stock A and Stock B is 0.02. The investor decides to allocate 40\%
of their investment in Stock A and the remaining 60\% in Stock B.

\medskip

What is the variance of the portfolio consisting of Stock A and Stock B?
Provide the answer as a decimal rounded to four decimal places.

\medskip

\textbf{Student response.}

\begin{lstlisting}[style=mdblock]
Let me solve this step by step.

The variance of a two-stock portfolio is calculated using the formula:

sigma_p^2 = w_A^2 x sigma_A^2 + w_B^2 x sigma_B^2 + 2 x w_A x w_B x Cov(A,B)

Where:
- w_A = weight of Stock A = 0.40
- w_B = weight of Stock B = 0.60
- sigma_A^2 = variance of Stock A = 0.04
- sigma_B^2 = variance of Stock B = 0.09
- Cov(A,B) = covariance between Stock A and Stock B = 0.02

Let me calculate:
- w_A^2 x sigma_A^2 = 0.40^2 x 0.04 = 0.16 x 0.04 = 0.0064
- w_B^2 x sigma_B^2 = 0.60^2 x 0.09 = 0.36 x 0.09 = 0.0324
- 2 x w_A x w_B x Cov(A,B) = 2 x 0.40 x 0.60 x 0.02 = 2 x 0.24 x 0.02 = 0.0096

Total variance = 0.0064 + 0.0324 + 0.0096 = 0.0484

Rounded to four decimal places: 0.0484

Let me write the Python program to compute this.
</think>
\end{lstlisting}

\begin{lstlisting}[style=pythonblock]
# Portfolio variance calculation
w_A = 0.40
w_B = 0.60
var_A = 0.04
var_B = 0.09
cov_AB = 0.02

# Portfolio variance formula: w_A^2 * var_A + w_B^2 * var_B + 2 * w_A * w_B * cov_AB
portfolio_variance = (w_A ** 2) * var_A + (w_B ** 2) * var_B + 2 * w_A * w_B * cov_AB

# Round to four decimal places
result = round(portfolio_variance, 4)

print(result)
\end{lstlisting}

\medskip

\textbf{Ground truth.}
\boxed{0.0484}

\medskip

{\setlength{\fboxsep}{0pt}\noindent\colorbox{gray!10}{\parbox{\linewidth}{\bfseries Capability analysis.}}}

The model correctly identifies the two-asset portfolio variance formula and incorporates all three required components: the weighted variance of Stock A, the weighted variance of Stock B, and their covariance term. It then translates the formulation into an executable Python program and obtains the reference value of $0.0484$. The case illustrates successful transfer from financial formula selection to precise executable computation under the PoT evaluation setting.

\medskip

{\setlength{\fboxsep}{0pt}\noindent\colorbox{gray!10}{\parbox{\linewidth}{\bfseries Capability demonstrated.}}}

\smallskip
\noindent
Financial formula composition and executable quantitative reasoning.

\end{tcolorbox}

\subsection{FinChain}

FinChain~\citep{xie2026finchain} evaluates verifiable multi-step financial reasoning across 58 topics in 12 financial domains. Its problems are generated from parameterized symbolic templates grounded in domain-specific financial formulas, with five templates per topic spanning basic, intermediate, and advanced reasoning levels. Each template is instantiated with randomly sampled variables and paired with executable logic for generating intermediate steps and final answers. This construction supports deterministic verification while primarily testing symbolic financial reasoning rather than retrieval or open-ended analysis.

FinChain was originally designed to evaluate both final-answer correctness
and step-level reasoning consistency through \textsc{ChainEval}. In our experiments, to consistent with the other OOD benchmarks, we report Pass@1 based on the correctness of the extracted final answer. We additionally inspect representative model responses to understand the reasoning behavior underlying these aggregate results. The following two cases: a successful example requiring correct financial-concept grounding and multi-step computation, and a failed example in which the local arithmetic is correct but relevant variables are omitted when constructing the overall calculation.

\textbf{Case 1: Deferred Tax Asset from Warranty Expense}

\begin{tcolorbox}[notitlebox]

\textbf{Problem.} NVIDIA reported a warranty expense of \$102610 in its financial statements under accrual accounting. However, only \$39809 of that is deductible for tax purposes in the current year. The applicable tax rate is 28\%. What is the resulting Deferred Tax Asset (DTA) from this temporary difference?

\medskip

\textbf{Student response.}

\begin{lstlisting}[style=mdblock]
Here's a thinking process that leads to the solution:

1. **Analyze the Request:**

    **Role:** Expert financial analyst.

    **Task:** Calculate the Deferred Tax Asset (DTA) based on provided financial data.

    **Input Data:**
        Warranty Expense (Book): $102,610
        Warranty Expense (Tax Deductible): $39,809
        Tax Rate: 28%

    **Output Format:** Step-by-step calculation, final answer in `\boxed{...}` (bare number, no symbols).

2. **Understand the Concept:**

    *Deferred Tax Asset (DTA)* arises when there is a temporary difference that results in taxable income in the future (meaning expenses are recognized for book purposes *before* they are recognized for tax purposes, or vice versa).

    Specifically, for a warranty expense:

        **Book (Financial Statements):** Expense is recognized when incurred (accrual basis). This reduces Book Income.

        **Tax (Income Tax Return):** Deduction is usually taken when the warranty is actually paid/settled (cash basis or specific tax rules). This means the tax deduction happens *later* than the book expense.

    *Temporary Difference:* The difference between the Book Expense and the Tax Deduction.

    *Calculation Logic:*

        1. Determine the temporary difference (the amount of expense recognized for books but not yet for tax).

        2. Multiply this difference by the applicable tax rate.

        3. Since the expense is recognized now for books (reducing taxable income *now* for books) but *not* for tax (reducing taxable income *later* for tax), this creates a future tax deduction. A future tax deduction is a Deferred Tax Asset.

3. **Step-by-Step Calculation:**

    **Step 1: Identify the Book Value vs. Tax Base (or simply the difference).**

        Book Warranty Expense = $102,610
        Tax Deductible Warranty Expense = $39,809
        The temporary difference is the portion of the expense recognized for financial reporting but not yet deductible for tax purposes.
        Temporary Difference = Book Expense - Tax Deduction
        Calculation: $102,610 - $39,809

    **Step 2: Perform the Subtraction.**

        $102,610 - $39,809 = $62,801

    **Step 3: Apply the Tax Rate.**

        Tax Rate = 28% (or 0.28)
        DTA = Temporary Difference $\times$ Tax Rate
        Calculation: $62,801 \times 0.28$

    **Step 4: Perform the Multiplication.**

        $62,801 \times 0.28$
        $62,801 \times 20 = 1,256,020$
        $62,801 \times 8 = 502,408$
        $1,256,020 + 502,408 = 1,758,428$ (Wait, let's do standard multiplication).
        $62,801 \times 0.28$
        $62801 \times 28$
        $62801 \times 8 = 502408$
        $62801 \times 20 = 1256020$
        $1256020 + 502408 = 1758428$
        Adjust decimals (2 places): $17,584.28$

4. **Verification of Logic:**

    Book Expense > Tax Deduction.

    Book Income < Taxable Income (in the current year).

    This creates a "Net Operating Loss" effect or simply a timing difference.

    In the future, when the warranty is paid, the tax deduction will occur.

    Tax savings in the future = (Future Deduction) * Tax Rate.

    The "Future Deduction" is the temporary difference calculated above ($62,801).

    Therefore, DTA = $17,584.28.

5. **Formatting the Output:**

    Show steps clearly.

    Final answer: `17584.28` inside the box.

    Check constraints: "no currency symbol, no thousands separators, no percent sign, no units".

6. **Drafting the Response:**

    *Step 1: Calculate the Temporary Difference.*

        Book Expense: $102,610
        Tax Deductible Amount: $39,809
        Difference: $102,610 - $39,809 = $62,801.

    *Step 2: Calculate the Deferred Tax Asset.*

        The difference represents a future deductible amount.
        DTA = Temporary Difference $\times$ Tax Rate.
        DTA = $62,801 \times 0.28$.

    *Step 3: Final Calculation.*

        $62,801 \times 0.28 = 17,584.28$.

7. **Final Review:**

    Did I interpret "warranty expense" correctly? Yes, warranty expense is accrued on books but often deducted on tax returns when paid (or based on actuals). If the book expense is higher than the tax deduction, it creates a DTA.

    Is the arithmetic correct?

        $102610 - 39809 = 62801$. Correct.
        $62801 \times 0.28 = 17584.28$. Correct.

    Are formatting constraints met? Yes.

8. **Construct Final Output.** (Proceed to generate output based on these steps).

</think>

To calculate the Deferred Tax Asset (DTA), we need to determine the temporary difference between the book value (financial accounting) and the tax base (tax accounting) regarding the warranty expense.

**Step 1: Calculate the Temporary Difference**

The temporary difference is the amount of the warranty expense recognized for financial reporting purposes (accrual) that has not yet been recognized for tax purposes (deductible).

**Book Warranty Expense:** $102,610

**Tax Deductible Warranty Expense:** $39,809

$$ \text{Temporary Difference} = \text{Book Expense} - \text{Tax Deduction} $$

$$ \text{Temporary Difference} = 102,610 - 39,809 $$

$$ \text{Temporary Difference} = 62,801 $$

This $62,801 represents an expense that reduced book income in the current year but will reduce taxable income in future years when the warranty claims are actually paid.

**Step 2: Calculate the Deferred Tax Asset**

A future tax deduction creates a Deferred Tax Asset. We multiply the temporary difference by the applicable tax rate.

**Temporary Difference:** $62,801

**Tax Rate:** 28% (0.28)

$$ \text{Deferred Tax Asset} = \text{Temporary Difference} \times \text{Tax Rate} $$

$$ \text{Deferred Tax Asset} = 62,801 \times 0.28 $$

**Calculation:**

$$ 62,801 \times 0.28 = 17,584.28 $$

\boxed{17584.28}
\end{lstlisting}

\medskip

\textbf{Ground truth.}

\begin{lstlisting}[style=artifact]
Step 1: Determine the portion of warranty expense not deductible in the current tax year.
        Temporary Difference = Reported Expense - Tax Deductible Now
                            = $102610 - $39809 = $62801

Step 2: Apply the tax rate to the temporary difference to compute the Deferred Tax Asset.
        DTA = Temporary Difference $\times$ Tax Rate
            = $62801 $\times$ (28/100)

Step 3: Perform the calculation.
        DTA = $17584.28

Step 4: Conclusion
        The Deferred Tax Asset arising from the temporary difference in warranty expense is $17584.28.
\end{lstlisting}

\medskip

{\setlength{\fboxsep}{0pt}\noindent\colorbox{gray!10}{\parbox{\dimexpr\linewidth-2\fboxsep}{\bfseries Capability analysis.}}}

The model correctly identifies the temporary difference between the
book-recognized warranty expense and the amount currently deductible for
tax purposes, obtaining $62{,}801$. It then correctly interprets this
difference as a future tax deduction and applies the 28\% tax rate to
obtain the Deferred Tax Asset of $17{,}584.28$. The success therefore
reflects both correct financial-accounting interpretation and accurate
multi-step computation.

\medskip

{\setlength{\fboxsep}{0pt}\noindent\colorbox{gray!10}{\parbox{\dimexpr\linewidth-2\fboxsep}{\bfseries Capability demonstrated.}}}

\smallskip
\noindent
Accounting concept grounding and multi-step quantitative reasoning.

\end{tcolorbox}

\textbf{Case 2: Multi-Factor Crypto Sentiment Score}

\begin{tcolorbox}[notitlebox]

\textbf{Problem.} For a crypto asset, sentiment is computed from multiple factors. It received 998 tweets with an average polarity of 0.87 and an engagement factor of 0.13. Additionally, there were 39 news articles with an average sentiment of 1.26 and a news influence of 0.14. Finally, the asset had a price change of \$6.73 adjusted by a factor of 0.30. If the overall sentiment score is the sum of the tweet-based, news-based, and price-based sentiment scores, what is the overall sentiment score?

\medskip

\textbf{Student response.}

\begin{lstlisting}[style=mdblock]
Here's a thinking process that leads to the solution:

1. **Analyze the Request:**
    **Role:** Expert financial analyst.
    **Task:** Calculate the overall sentiment score for a crypto asset based on provided data.
    **Method:** Step-by-step calculation showing intermediate steps.
    **Output Format:** Final answer in `\boxed{...}`. No currency symbols, no commas, no percent signs, no units.

2. **Deconstruct the Problem:**
    **Goal:** Calculate `Overall Sentiment Score`.
    **Formula:** `Overall Sentiment Score` = `Tweet-based Score` + `News-based Score` + `Price-based Score`.

3. **Analyze the Components:**

    **Component 1: Tweet-based Score**

        Data provided:
            Number of tweets = 998 (Likely irrelevant for the calculation unless specified as a multiplier, but usually sentiment scores are weighted by engagement/polarity).
            Average polarity = 0.87.
            Engagement factor = 0.13.

        *Interpretation:* How is the score derived? Usually, it's a weighted average or a product of the factors. Given the phrasing "sentiment is computed from multiple factors", and the specific mention of "average polarity" and "engagement factor", a standard approach in these types of logic puzzles is to multiply the sentiment metric (polarity) by the weight/impact metric (engagement factor). Alternatively, it could be a sum, but "factor" usually implies multiplication in this context. Let's look at the other components to see if a pattern emerges.

        *Hypothesis 1 (Multiplication):* $Score_{tweet} = Polarity \times Engagement$

        *Hypothesis 2 (Sum):* $Score_{tweet} = Polarity + Engagement$ (Unlikely for "factors").

        *Hypothesis 3 (Weighted Sum):* $Score_{tweet} = (Polarity \times Weight) + ...$ (No weights given other than the factor).

        *Decision:* The most logical interpretation of "score computed from... average polarity... and engagement factor" is the product: $0.87 \times 0.13$. *Self-Correction/Refinement:* Sometimes "factor" implies a weight applied to the value. Let's calculate $0.87 \times 0.13$.

        Calculation: $0.87 \times 0.13 = 0.1131$.

    **Component 2: News-based Score**

        Data provided:
            Number of articles = 39 (Likely irrelevant for the score calculation itself, just volume).
            Average sentiment = 1.26.
            News influence = 0.14.

        *Interpretation:* Similar to tweets, the score is likely the sentiment multiplied by the influence factor.

        Calculation: $1.26 \times 0.14$.
        $1.26 \times 0.10 = 0.126$
        $1.26 \times 0.04 = 0.0504$
        $0.126 + 0.0504 = 0.1764$.

    **Component 3: Price-based Score**

        Data provided:
            Price change = $6.73.
            Adjustment factor = 0.30.

        *Interpretation:* The score is the price change adjusted by the factor.

        Calculation: $6.73 \times 0.30$.
        $6.73 \times 3 = 20.19$
        $20.19 / 10 = 2.019$.

4. **Synthesize and Calculate:**

    **Tweet-based Score:** $0.87 \times 0.13 = 0.1131$
    **News-based Score:** $1.26 \times 0.14 = 0.1764$
    **Price-based Score:** $6.73 \times 0.30 = 2.019$

    **Total:** $0.1131 + 0.1764 + 2.019$

    *Step-by-step Addition:*
        $0.1131 + 0.1764 = 0.2895$
        $0.2895 + 2.019 = 2.3085$

5. **Review and Verification:**

    Does the logic hold?

        "Tweet-based sentiment score" = Polarity * Engagement? Yes, this is standard for sentiment analysis weighting.
        "News-based sentiment score" = Sentiment * Influence? Yes.
        "Price-based sentiment score" = Price Change * Factor? Yes.
        "Overall" = Sum of components? Yes, explicitly stated in the prompt.

    Are there any alternative interpretations?

        What if the number of tweets/articles matters? Usually, in these specific types of prompt-based math problems, extraneous data (like "998 tweets") is provided to test if the solver can filter relevant information. If I were to weight by volume (e.g., $0.87 \times 0.13 \times 998$), the numbers would explode and likely not make sense as a "sentiment score" (which usually stays within a normalized range or a specific financial metric range). The prompt asks for "sentiment scores" derived from the factors. The most direct mapping is Value $\times$ Factor.

        Let's check the wording again: "received 998 tweets... Additionally, there were 39 news articles... Finally, the asset had a price change...".

        If the calculation required volume, it would usually say "weighted by volume" or "total score". Since it asks for the "tweet-based sentiment score" derived from "average polarity" and "engagement factor", the volume (998) is context, not a calculation variable.

        Let's double-check the math.

            $87 \times 13$: $80 \times 13 = 1040$; $7 \times 13 = 91$; $1040 + 91 = 1131$. Decimal places: 4. -> $0.1131$. Correct.

            $126 \times 14$: $126 \times 10 = 1260$; $126 \times 4 = 504$; $1260 + 504 = 1764$. Decimal places: 4. -> $0.1764$. Correct.

            $673 \times 3$: $600 \times 3 = 1800$; $70 \times 3 = 210$; $3 \times 3 = 9$; $1800+210+9 = 2019$. Decimal places: 3 (since $0.30$ is effectively 2 decimal places, $6.73$ is 2, total 4? No, $6.73 \times 0.30$. $6.73 \times 3 = 20.19$. $20.19 \times 0.1 = 2.019$. Correct.

            Sum:
                $0.1131$
              $+ 0.1764$
              $+ 2.0190$
              -----------
                $0.2895$
              $+ 2.0190$
              -----------
                $2.3085$

6. **Formatting:**

    The prompt asks for the final answer inside `\boxed{...}`.
    No currency symbol ($).
    No thousands separators (commas).
    No percent sign (%).
    No units.
    Just the number.

    Result: 2.3085

7. **Final Polish:**

    Write down the steps clearly as requested.
    State the formula used for each component.
    Sum them up.
    Box the final number.

    *Self-Correction on "Price Change":* Is it possible the price change is a percentage? It says "$6.73". That's a dollar amount. The factor is 0.30. So $6.73 * 0.30 = 2.019$. This seems consistent.

    *Self-Correction on "Sentiment":* Sentiment scores can be negative. Here all inputs are positive.

    *Self-Correction on "Tweets/Articles count":* I will explicitly mention that these counts are not used in the calculation to justify the exclusion of 998 and 39.

    *Wait, is there any ambiguity about "engagement factor"?* Could it be added? "Average polarity of 0.87 and an engagement factor of 0.13". If I add them: $0.87 + 0.13 = 1.0$. If I multiply: $0.1131$. In financial modeling contexts (like the one implied by "financial analyst"), "factors" are almost exclusively multipliers. If it were a sum, it would usually say "plus". I will proceed with multiplication.

    *Is there any ambiguity about "price change adjusted by a factor"?* "Adjusted by" implies multiplication (scaling).

    *Is there any ambiguity about the sum?* "Overall sentiment score is the sum of..." - Explicit.

    *Final check of the calculation:*
        Tweet: $0.87 \times 0.13 = 0.1131$
        News: $1.26 \times 0.14 = 0.1764$
        Price: $6.73 \times 0.30 = 2.019$
        Sum: $0.1131 + 0.1764 + 2.019 = 2.3085$

    The prompt asks for "the overall sentiment score".
    I will output 2.3085.

    Wait, could "price change" be treated differently? If the price change is $6.73, and the factor is 0.30.
    Is it possible the user expects me to treat the count (998, 39) as weights?
    "received 998 tweets...". If I calculate $0.87 \times 0.13 \times 998$, that equals 1131.
    If I calculate $1.26 \times 0.14 \times 39$, that equals 6.9444.
    If I calculate $6.73 \times 0.30$, that equals 2.019.
    Sum = $1131 + 6.94 + 2.019 \approx 1140$.
    Which makes more sense? A "Sentiment Score" of 1140 is high, but possible. A "Sentiment Score" of 2.3 is also possible.
    However, usually, "factors" (engagement factor, news influence, adjustment factor) are designed to normalize or weight the raw sentiment (polarity/sentiment). The raw counts (998, 39) are usually volume metrics. If the prompt wanted volume weighting, it would likely say "weighted by the number of tweets".
    Furthermore, "Engagement factor" usually implies a metric like 0.13 (low to high). "News influence" 0.14. "Adjustment factor" 0.30. These look like weights.
    If I use the counts, the "Engagement factor" becomes redundant if the count is used as the weight.
    Therefore, the most robust interpretation is: Score = (Metric) * (Factor). The counts are distractors.

    Let's check the constraints again. "Expert financial analyst". In analyst reports, you aggregate signals.
    Signal 1: Polarity (0.87) * Engagement (0.13).
    Signal 2: Sentiment (1.26) * Influence (0.14).
    Signal 3: Price ($6.73) * Factor (0.30).
    This seems the most consistent with the provided variables.

    Let's check if there's any other interpretation of "adjusted by".
    If price change is $6.73, and adjusted by 0.30.
    Maybe it's $6.73 / 0.30$? No, "adjusted by" usually means scaling.
    Maybe it's $6.73 + 0.30$? No, factors are multipliers.

    Okay, I'm confident in the multiplication approach.

    One more check: "average sentiment of 1.26". Sentiment scores often range -1 to 1, or 0 to 1, or 0 to 100. 1.26 is slightly above 1. This is fine.
    Polarity 0.87 is within 0-1.
    The resulting score 2.3085 is the sum of these weighted components.

    Final check on formatting: "no currency symbol, no thousands separators, no percent sign, no units, no extra words".
    So, `2.3085`.

    Wait, is it possible the "price change" is a percentage? "$6.73". The dollar sign indicates currency, not percentage. So it is an absolute value.

    Let's write out the steps.
    Step 1: Calculate Tweet-based score.
    Step 2: Calculate News-based score.
    Step 3: Calculate Price-based score.
    Step 4: Sum them.

    Wait, I need to make sure I don't box the unit "2.3085" with a label. Just the number.

    Double check the math one last time.

    $0.87 \times 0.13$:
        $87 \times 13 = 87 \times (10 + 3) = 870 + 261 = 1131$.
        Decimals: 2 + 2 = 4.
        $0.1131$.

    $1.26 \times 0.14$:
        $126 \times 14 = 126 \times (10 + 4) = 1260 + 504 = 1764$.
        Decimals: 2 + 2 = 4.
        $0.1764$.

    $6.73 \times 0.30$:
        $673 \times 30 = 20190$.
        Decimals: 2 + 2 = 4.
        $2.0190$.

    Sum:
        $0.1131$
        $0.1764$
        $2.0190$
        -------
        $1+4+0 = 5$
        $3+6+9 = 18$ (carry 1)
        $1+7+1+1 = 10$ (carry 1)
        $1+1+0+1 = 3$
        $0+0+2 = 2$
        Result: $2.3085$.

    Looks solid.

    One nuance: "price change of $6.73 adjusted by a factor of 0.30".
    Does "adjusted by" mean added to? No.
    Does it mean divided by? No.
    Does it mean multiplied? Yes.

    Another nuance: "average polarity of 0.87 and an engagement factor of 0.13".
    Could it be $0.87 + 0.13$?
    If I add them: $1.0$.
    If I add news: $1.26 + 0.14 = 1.4$.
    If I add price: $6.73 + 0.30 = 7.03$.
    Total: $1.0 + 1.4 + 7.03 = 9.43$.
    However, "factor" strongly implies multiplication in mathematical modeling contexts (e.g. "influence factor", "adjustment factor"). A "factor" modifies the base value. An "engagement factor" of 0.13 suggests that the engagement is low (13%), so it should dampen the polarity score. If it were additive, a factor of 0.13 adds 13 points to a 0.87 polarity? That would make the score 1.0. While possible, multiplication is the standard interpretation of "factor" in weighted scoring models. I will stick with multiplication.

    Wait, looking at the price change: $6.73. If this is a dollar amount, and the factor is 0.30.
    If I multiply, I get ~2.
    If I add, I get ~7.
    Given the other scores are small (0.11, 0.17), having a price score of 2.019 makes the total 2.3.
    If I added, the total would be 9.43.
    Usually, sentiment scores are normalized. 2.3 is a plausible "score". 9.43 is less "normalized" but possible.
    However, "adjusted by a factor" is the key phrase. If I have a value of 100 and adjust it by a factor of 0.5, I get 50. I do not get 100.5.
    So multiplication is the only linguistically correct interpretation of "adjusted by a factor".

    Final check on "998 tweets" and "39 news articles".
    If these were meant to be used, the problem would likely ask for a "volume-weighted sentiment". The prompt asks for "sentiment score... computed from multiple factors". The factors listed are Polarity, Engagement, Sentiment, Influence, Price, Factor. The counts are not labeled as "factors".
    Therefore, counts are distractors.

    Plan:
    1. Define the formula for each component (Metric * Factor).
    2. Calculate Tweet component.
    3. Calculate News component.
    4. Calculate Price component.
    5. Sum them.
    6. Box result.

    Wait, is "price change" a metric? Yes. "Adjusted by a factor". Yes.
    Is "news influence" a factor? Yes.
    Is "engagement factor" a factor? Yes.

    Ready to write.
</think>

To calculate the overall sentiment score, we need to compute the individual scores for the tweet-based, news-based, and price-based components, and then sum them up. The problem provides specific metrics and factors for each component. We interpret "factors" (engagement factor, news influence, adjustment factor) as multipliers applied to the base metrics (average polarity, average sentiment, price change). The volume counts (998 tweets, 39 news articles) are treated as context and not included in the calculation, as the factors provided serve as the weights.

**Step 1: Calculate the Tweet-based Sentiment Score**

**Base Metric:** Average Polarity = 0.87

**Factor:** Engagement Factor = 0.13

**Calculation:** $0.87 \times 0.13$

    $0.87 \times 0.10 = 0.087$
    $0.87 \times 0.03 = 0.0261$
    $0.087 + 0.0261 = 0.1131$

**Tweet-based Score:** 0.1131

**Step 2: Calculate the News-based Sentiment Score**

**Base Metric:** Average Sentiment = 1.26

**Factor:** News Influence = 0.14

**Calculation:** $1.26 \times 0.14$

    $1.26 \times 0.10 = 0.126$
    $1.26 \times 0.04 = 0.0504$
    $0.126 + 0.0504 = 0.1764$

**News-based Score:** 0.1764

**Step 3: Calculate the Price-based Sentiment Score**

**Base Metric:** Price Change = $6.73

**Factor:** Adjustment Factor = 0.30

**Calculation:** $6.73 \times 0.30$

    $6.73 \times 0.3 = 2.019$

**Price-based Score:** 2.019

**Step 4: Calculate the Overall Sentiment Score**

**Formula:** Tweet-based Score + News-based Score + Price-based Score

**Calculation:** $0.1131 + 0.1764 + 2.019$

    $0.1131 + 0.1764 = 0.2895$
    $0.2895 + 2.019 = 2.3085$

The overall sentiment score is 2.3085.

\boxed{2.3085}
\end{lstlisting}

\medskip

\textbf{Ground truth.}

\begin{lstlisting}[style=artifact]
Step 1: Compute tweet-based sentiment: 998 * 0.87 * 0.13 = 112.87.
Step 2: Compute news-based sentiment: 39 * 1.26 * 0.14 = 6.88.
Step 3: Compute price-based sentiment: 6.73 * 0.30 = 2.02.
Step 4: Sum all components: 112.87 + 6.88 + 2.02 = 121.77.
\end{lstlisting}

\medskip

{\setlength{\fboxsep}{0pt}\noindent\colorbox{gray!10}{\parbox{\dimexpr\linewidth-2\fboxsep}{\bfseries Failure analysis.}}}

The arithmetic is internally consistent with the formula chosen by the
model, but the formula itself omits two relevant quantities from the
problem. In particular, the model explicitly treats the numbers of tweets
and news articles, 998 and 39, as contextual distractors. Under the
benchmark specification, these quantities scale the corresponding average
sentiment signals, yielding $998\times0.87\times0.13=112.87$ and
$39\times1.26\times0.14=6.88$. Omitting these volume terms reduces the
prediction to $2.3085$ instead of the reference value $121.77$. The error
therefore arises before arithmetic execution, from an incorrect
composition of the variables specified in the problem.

\medskip

{\setlength{\fboxsep}{0pt}\noindent\colorbox{gray!10}{\parbox{\dimexpr\linewidth-2\fboxsep}{\bfseries Failure type.}}}

\smallskip
\noindent
Relevant-variable omission and incorrect factor composition.

\end{tcolorbox}

\end{document}